\documentclass{article}

\PassOptionsToPackage{numbers, compress}{natbib}

 \usepackage[main, final]{neurips_2026}

\usepackage[utf8]{inputenc} \usepackage[T1]{fontenc}    \usepackage{hyperref}       \usepackage{url}            \usepackage{booktabs}       \usepackage{amsfonts}       \usepackage{nicefrac}       \usepackage{microtype}      \usepackage{xcolor}         \usepackage{amsmath}
\usepackage{amssymb}
\usepackage{mathtools}
\usepackage{amsthm}
\usepackage{microtype}
\usepackage{graphicx}
\usepackage{subfigure}
\usepackage{booktabs} \usepackage{svg}
\usepackage{multirow}
\usepackage{multicol}
\usepackage{caption}
\usepackage{wrapfig}
\usepackage{amsmath,amsfonts,bm}

\def\eqref#1{equation~\ref{#1}}
\def\1{\bm{1}}

\def\ve{{\bm{e}}}

\def\vq{{\bm{q}}}

\def\vt{{\bm{t}}}

\def\vw{{\bm{w}}}
\def\vx{{\bm{x}}}
\def\vy{{\bm{y}}}
\def\vz{{\bm{z}}}

\def\evbeta{{\beta}}

\def\mE{{\bm{E}}}

\def\mI{{\bm{I}}}

\def\mS{{\bm{S}}}

\def\mX{{\bm{X}}}

\def\mZ{{\bm{Z}}}

\DeclareMathAlphabet{\mathsfit}{\encodingdefault}{\sfdefault}{m}{sl}
\SetMathAlphabet{\mathsfit}{bold}{\encodingdefault}{\sfdefault}{bx}{n}

\def\sC{{\mathbb{C}}}

\def\sL{{\mathbb{L}}}
\def\sM{{\mathbb{M}}}

\def\sX{{\mathbb{X}}}

\newcommand{\R}{\mathbb{R}}

\usepackage[capitalize,noabbrev]{cleveref}

\theoremstyle{plain}
\newtheorem{theorem}{Theorem}[section]
\newtheorem{proposition}[theorem]{Proposition}

\theoremstyle{definition}

\theoremstyle{remark}

\title{The PFAD Not Taken: Characterizing Polysemanticity via Feature Affine Decomposition}

\author{\textbf{Kirill Bykov}$^{1,2,3}$\thanks{Corresponding author: \texttt{kirill.bykov@tum.de}} \quad
\textbf{María A. Bravo}$^{1,2,3}$ \quad
\textbf{Laura Kopf}$^{4,5}$ \quad
\textbf{Zeynep Akata}$^{1,2,3}$\\
{\small
$^1$Technical University of Munich\quad
$^2$Helmholtz Munich\quad
$^3$Munich Center for Machine Learning}\\
{\small
$^4$BIFOLD\quad
$^5$Technical University of Berlin}
}

\begin{document}

\maketitle

\begin{abstract}
Polysemanticity refers to a neural feature responding to several apparently unrelated patterns. Inspecting only the inputs that activate it most strongly can miss patterns that elicit moderate responses. We introduce PFAD (Polysemanticity via Feature Affine Decomposition), which fits a hard-routed mixture of affine models to a feature's responses across a sampled dataset. Each component is described through representative images and, when available, aligned text labels. We summarize component prevalence and geometric distinctness using the Effective Decomposition Rank (EDR), interpreted relative to the dataset, reference embedding, routing rule, and model-selection settings. In controlled experiments with known mixtures, EDR increases with the number of source components at several model-selection thresholds. PFAD also partially recovers a common response pattern absent from the examples that elicit the strongest activations. For neurons in vision models, several gains in the coherence of the fitted patterns persist when measured in a separate embedding space. These results suggest that understanding polysemanticity requires examining how a feature responds across the data distribution, including to inputs that elicit moderate activations.
\end{abstract}

\section{Introduction}

A recurring finding in mechanistic interpretability is that many neurons and features are \textit{polysemantic}: they respond to multiple, seemingly unrelated patterns rather than to a single coherent concept~\cite{scherlis2022polysemanticity, olah2020zoom, elhage2022toy}. Yet it remains unclear how to systematically characterize these different response patterns across the data distribution. Existing evidence often comes from top-activating examples, feature visualizations, or hand-selected case studies. These diagnostics can reveal striking cases, but they are qualitative, sensitive to dataset coverage, and restricted to activation extremes~\cite{olah2017feature, bills2023language, huben2024sparse}. They can therefore miss response patterns expressed at moderate activation levels or suggest an incomplete picture of a feature's behavior.

We study polysemanticity through \textit{functional heterogeneity}: a feature is functionally heterogeneous when its activation is better described by different local functions on different subsets of the data than by a single global explanation. This shifts the question from assigning one label to a neuron toward decomposing its behavior across the full distribution. Motivated by the \textit{Linear Representation Hypothesis}~\cite{park2024linear, elhage2022toy}, we use affine readouts as the atomic unit of this decomposition. To make the readouts interpretable, we use a reference image embedding space, typically a vision-language embedding space where images and text are aligned~\cite{radford2021learning, moayeri2023text2concept, trager2023linearspaces}.

\begin{figure*}[t]
  \centering
  \includegraphics[width=\textwidth]{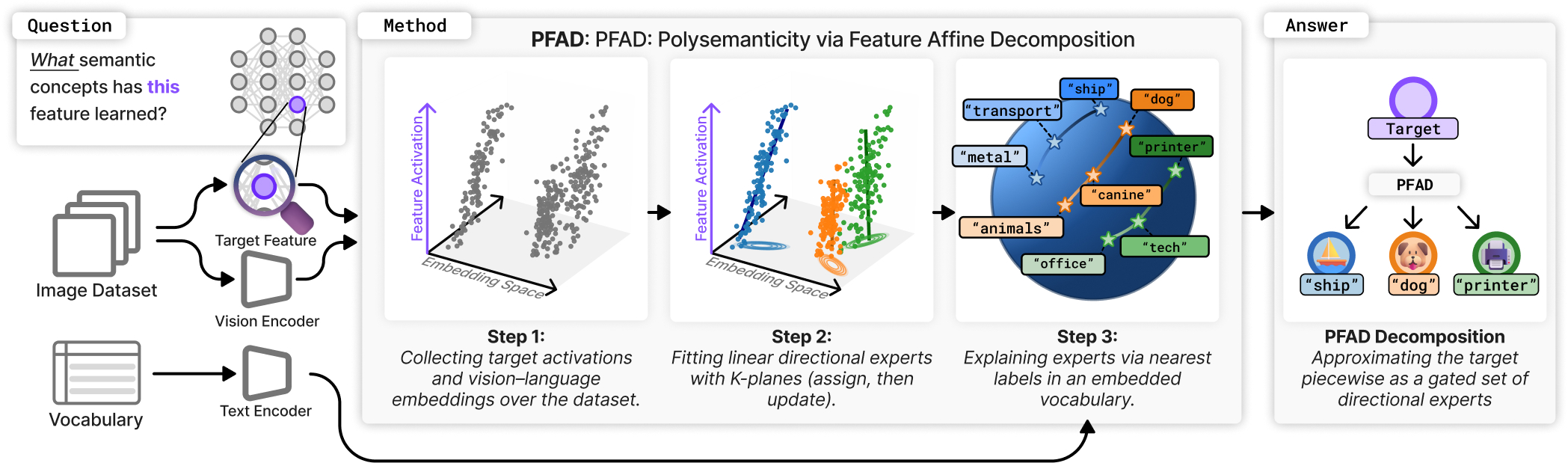}
\caption{\textbf{Overview of PFAD.} For each image, PFAD records the target feature's activation and a reference embedding. It alternates between assigning images to experts using both quantities and refitting an affine response model to each assigned subset. For the selected decomposition, representative images are used to retrieve labels from an aligned text vocabulary.}
  \label{fig:pfad_overview}
  \vspace{-1em}
\end{figure*}

We introduce \textbf{PFAD} (\textit{Polysemanticity via Feature Affine Decomposition}), a streaming method that decomposes a scalar feature into a hard-routed mixture of affine experts in a reference embedding space. As illustrated in \Cref{fig:pfad_overview}, PFAD iteratively increases the number of experts, alternating between assigning samples to the expert that best predicts the observed feature response and updating experts via closed-form ridge regression. The fitted experts are interpreted using representative images and, when text alignment is available, retrieved labels, producing a multi-component explanation rather than a single label. Because the nominal expert count can be inflated by collapsed or redundant experts, we further define the \textbf{Effective Decomposition Rank} (EDR), the effective rank of the usage-weighted expert similarity matrix, which summarizes the prevalence and geometric distinctness of fitted components relative to the chosen reference embedding space.

Our contributions are: (i) We study polysemanticity through functional heterogeneity, characterizing how different regions of the data distribution are explained by different affine readouts. (ii) We introduce PFAD, a streaming method that decomposes scalar features into hard-routed affine experts and decodes them into concept atlases. (iii) We define the Effective Decomposition Rank (EDR), a reference-dependent effective-rank measure accounting for expert usage and redundancy. (iv) We validate PFAD on controlled composites and real vision features, demonstrating recovery of response patterns missed by top-activation inspection and coherence improvements that partially persist under independent evaluation.

\section{Related Work}
\label{sec:related_work}

\textbf{Polysemanticity.}
\label{sec:rw_polysemanticity}
Polysemanticity describes features responding to multiple, apparently unrelated concepts~\cite{olah2020zoom}. Much of its early motivation comes from a small set of illustrative features identified through feature visualization and top-activation inspection~\cite{olah2017feature,nguyen2016multifaceted}; representative cases are summarized in Appendix~\ref{app:related_work_polysemantic_examples}. Superposition provides a theoretical account of how multiple sparse factors can share representational dimensions~\cite{elhage2022toy,scherlis2022polysemanticity}, while optimization dynamics offer another explanation~\cite{lecomte2024causes}. More recently,~\citet{cammarata2026clean} argues that several canonical examples reflect coherent shared patterns and generalization, challenging their interpretation as mixtures of unrelated concepts. These competing interpretations motivate systematic characterization of feature behavior beyond individual examples.

\textbf{Dictionary learning.}
\label{sec:rw_dictionary_learning}
Sparse autoencoders (SAEs) learn overcomplete sparse features intended to separate superposed representations into more interpretable units \cite{bricken2023towards,huben2024sparse,gao2025scaling}. The Linear Representation Hypothesis motivates studying semantic structure through linear directions and readouts \cite{park2024linear,elhage2022toy}, with applications in vision-language concept alignment \cite{radford2021learning,moayeri2023text2concept,trager2023linearspaces, bravo2023ovad}, implicit user modeling \cite{holmov2026usermodelextractionbelief}, and refusal behavior in LLMs \cite{arditi2024refusal}. However, linear accessibility and sparse reconstruction do not themselves establish semantic purity. Recent work questions whether SAE objectives distinguish monosemantic from polysemantic features \cite{minegishi2025rethinking}, shows that top-activation analysis can miss minority components \cite{ma2026revising}, and finds residual polysemanticity after decomposition \cite{fereidouni2026evaluating}. These findings motivate evaluating the functional heterogeneity of individual features beyond their sparsity or reconstruction performance.

\textbf{Feature description methods.}
\label{sec:rw_feature_description}
After dictionary learning, the resulting latents still need to be interpreted in terms of the input patterns they respond to. Early approaches inspected highly activating natural examples or used activation maximization to synthesize representative inputs \cite{erhan2009visualizing,olah2017feature,borowski2020natural,fel2023unlocking}, although synthesized visualizations can be manipulated without substantially affecting model performance \cite{bareeva2025manipulating}. Other approaches include segmentation-based alignment \cite{bau2017network}, captioning \cite{hernandez2022natural}, CLIP-based labeling \cite{oikarinen2023clipdissect}, and automated explanation pipelines \cite{bills2023language,karvonen2025activation}. While many methods provide a single description, compositional explanations \cite{muCompositionalExplanationsNeurons2021} and INVERT \cite{bykov2023labeling} support richer descriptions. Several protocols evaluate the quality of such descriptions \cite{oikarinen2025evaluating}, including CoSy \cite{kopf2024cosy}, which assesses how well a description matches a feature by comparing its activations on images generated by a text-to-image model conditioned on that description with those on natural control images.

\textbf{Mixture models and affine experts.}
\label{sec:rw_mixture}
 PFAD’s alternating assignment and affine-regression updates build on K-plane regression \cite{manwani2015k}, closely related to hard-assignment mixture-of-experts models. Sparse routing encourages specialization across input regions \cite{shazeer2017outrageously}, and recent work links routing sparsity to feature monosemanticity \cite{herbst2026expert}. The Polytope Lens \cite{black2022interpreting} offers a complementary geometric perspective by relating heterogeneous neuron behavior to disconnected piecewise-linear activation regions. Using these established models to measure functional heterogeneity requires accounting for fit, component usage, and redundancy within a chosen reference space.

\section{Method}
\label{sec:method}

We describe PFAD, a method for decomposing a scalar feature into local affine functions in a reference embedding space. We then introduce the Effective Decomposition Rank (EDR), which summarizes the usage and geometric distinctness of the fitted components.

\subsection{Motivation}
\label{sec:method_motivation}

We study polysemanticity as \textit{functional heterogeneity}: a feature $f:\sX\to\R$ (e.g., a neuron activation) may be better approximated by several local functions than by a single global one. We model this as a hard-gated mixture of $K$ functions,
\begin{equation}
  f(\vx_n) \approx g_{a_n}(\vx_n),
  \qquad a_n = h(\vx_n, f(\vx_n)).
  \label{eq:general_hard_mixture}
\end{equation}
Here, $g_k$ is a local function, and $h$ is a gating function that assigns each sample to one of the $K$ experts using its input and observed activation. Since the assignment depends on the observed activation, PFAD describes the feature's behavior rather than predicting it from the input alone.

Following the Linear Representation Hypothesis~\cite{park2024linear}, we model each function as an affine readout of a reference image embedding $\vz(\vx)\in\R^D$:
\begin{equation}
  g_k(\vx)=\vw_k^\top\vz(\vx)+b_k.
  \label{eq:affine_expert}
\end{equation}
These experts capture different functional patterns, which need not correspond to independent semantic concepts.

\subsection{PFAD: Polysemanticity via Feature Affine Decomposition}
\label{sec:method_pfad}

PFAD fits the hard-gated mixture in~\cref{eq:general_hard_mixture} using the affine experts in~\cref{eq:affine_expert}. Given samples $\{\vx_n\}_{n=1}^N$, activations $y_n=f(\vx_n)$, and reference embeddings $\vz_n=\vz(\vx_n)$, PFAD approximates
\begin{equation}
  \tilde y_n
  \approx
  \vw_{h(\vx_n,\tilde y_n)}^\top\vz_n
  +b_{h(\vx_n,\tilde y_n)}.
  \label{eq:pfad_high_level}
\end{equation}
For each $K$, PFAD alternates between assigning samples to experts and refitting the experts. Starting from $K=1$, it increases the number of experts until a validation fidelity threshold is reached.

Before fitting, activations are standardized using the training-set mean and standard deviation,
\begin{equation}
  \tilde y_n=\frac{y_n-\mu_y}{\sigma_y}.
  \label{eq:standardization}
\end{equation}
For fixed $K$, the reconstruction objective is
\begin{equation}
  \sL_K
  =
  \sum_{k=1}^{K}
  \sum_{n:h(\vx_n,\tilde y_n)=k}
  \left(\tilde y_n-\vw_k^\top\vz_n-b_k\right)^2.
  \label{eq:pfad_loss}
\end{equation}

This expression defines the reconstruction loss. The implemented procedure alternates between regularized sample assignments and conditional affine fits. Because assignment also depends on prototypes and usage statistics, we do not claim that every iteration decreases this reconstruction loss.

\paragraph{Assignment.} For each sample and expert, PFAD computes the prediction and squared residual,
\begin{equation}
  \mu_{nk}=\vw_k^\top\vz_n+b_k,
  \qquad
  r^2_{nk}=(\tilde y_n-\mu_{nk})^2.
  \label{eq:prediction_residual}
\end{equation}
Samples are assigned by minimizing the residual together with prototype-alignment and usage-balancing terms:
\begin{equation}
  h(\vx_n,\tilde y_n)
  =
  \arg\min_k
  \left[
    r^2_{nk}
    +
    \frac{\lambda_{\mathrm{inter}}}{K-1}
    \sum_{\ell\neq k}
    \max\!\left(0,\hat{\vz}_n^\top\hat{\vt}_\ell\right)
    -
    \eta\,\bar s\,\delta_k
  \right].
  \label{eq:assignment_step}
\end{equation}
Here, $\hat{\vz}_n=\vz_n/\|\vz_n\|_2$, and $\hat{\vt}_\ell$ is a running prototype computed from high-activation samples assigned to expert $\ell$ (see Appendix~\ref{app:evaluation:hyperparameter}). For fixed prototypes, the first regularization term effectively rewards alignment with the selected expert's prototype. The balancing term favors underused experts, where $\delta_k$ is the usage deficit, $\bar s$ is the mean routing score, and $\eta$ controls its strength. For $K=1$, all samples are assigned to the single expert.

Because routing uses the observed activation, PFAD produces an oracle-conditioned decomposition rather than an input-only routing model (see Appendix~\ref{app:routing_ablation}).

\paragraph{Update.} Given assignments $R_k=\{n:h(\vx_n,\tilde y_n)=k\}$, each expert is refitted independently. Let $\mX_k=[\mathbf{1}\mid\mZ_k]$ and $\evbeta_k=(b_k,\vw_k^\top)^\top$. The ridge update is
\begin{equation}
  \evbeta_k
  =
  \left(\mX_k^\top\mX_k+\lambda\mI\right)^{-1}
  \mX_k^\top\tilde{\vy}_k.
  \label{eq:update}
\end{equation}
We use Cholesky decomposition when possible, with jitter and least-squares fallback for numerical stability.

\paragraph{Selecting the decomposition.} PFAD selects the smallest $K$ whose ordinary validation reconstruction fidelity satisfies $R^2_K\geq\tau$. Since routing uses observed activations, this measures oracle-conditioned reconstruction rather than input-only prediction. If no candidate reaches $\tau$, PFAD applies a patience-based stopping rule on the improvement in $R^2_K$ (see Appendix~\ref{app:hyperparameters}).

\paragraph{Describing experts.} Each expert is described using its highest-prediction assigned images. For expert $k$, we rank samples in $R_k$ by $\mu_{nk}=\vw_k^\top\vz_n+b_k$ and select a set of representative images $I_k\subset R_k$. Their embeddings form a normalized query,
\[
  \vq_k=
  \frac{\sum_{n\in I_k}\vz_n}
       {\left\|\sum_{n\in I_k}\vz_n\right\|_2}.
\]
For text-aligned reference embeddings, candidate labels with normalized text embeddings $\hat{\vt}_j$ are ranked by $s_{kj}=\hat{\vt}_j^\top\vq_k$. For image-only embeddings, experts are described using their image exemplars.

\subsection{Effective Decomposition Rank}
\label{sec:method_edr}

The selected number of experts $K_\tau$ may overstate the effective complexity of the decomposition, since some experts are rarely used or have similar representatives. We therefore define the \textbf{Effective Decomposition Rank} (EDR), which accounts for expert usage and redundancy.

For each expert $k$, let $T_k$ be its top-$M$ assigned training samples ranked by predicted activation. We define its representative as the normalized mean of their embeddings,
\begin{equation}
  \hat{\ve}_k
  =
  \frac{\sum_{n\in T_k}\vz_n}
       {\left\|\sum_{n\in T_k}\vz_n\right\|_2}.
  \label{eq:expert_representative}
\end{equation}
Let $\pi_k=|R_k|/N$ denote the fraction of training samples assigned to expert $k$. We construct the usage-weighted similarity matrix
\begin{equation}
  \tilde{\ve}_k^\top=\sqrt{\pi_k}\hat{\ve}_k^\top,
  \qquad
  \mS_\pi=\tilde{\mE}\tilde{\mE}^\top,
  \label{eq:expert_similarity_matrix}
\end{equation}
where $\tilde{\mE}$ contains the weighted representatives as rows. This weighting reduces the contribution of rarely used experts.

Let $\lambda_i(\mS_\pi)$ be the eigenvalues of $\mS_\pi$, with normalized spectrum
\begin{equation}
  p_i=
  \frac{\lambda_i(\mS_\pi)}
       {\sum_j\lambda_j(\mS_\pi)}.
  \label{eq:normalized_spectrum}
\end{equation}
Using the convention $0\log 0=0$, the EDR is defined as
\begin{equation}
  \mathrm{EDR}(f)
  =
  \exp\left(-\sum_i p_i\log p_i\right).
  \label{eq:edr}
\end{equation}

This follows the standard entropy-based effective-rank construction~\cite{roy2007effective,hill1973diversity, jost2006entropy}. As shown in \cref{prop:edr_basic_properties}, EDR lies between $1$ and the number of active experts. It equals $1$ when the active representatives span a single direction and approaches $K_\tau$ when experts have balanced usage and orthogonal representatives.

\begin{figure}
  \centering
  \includegraphics[width=\textwidth]{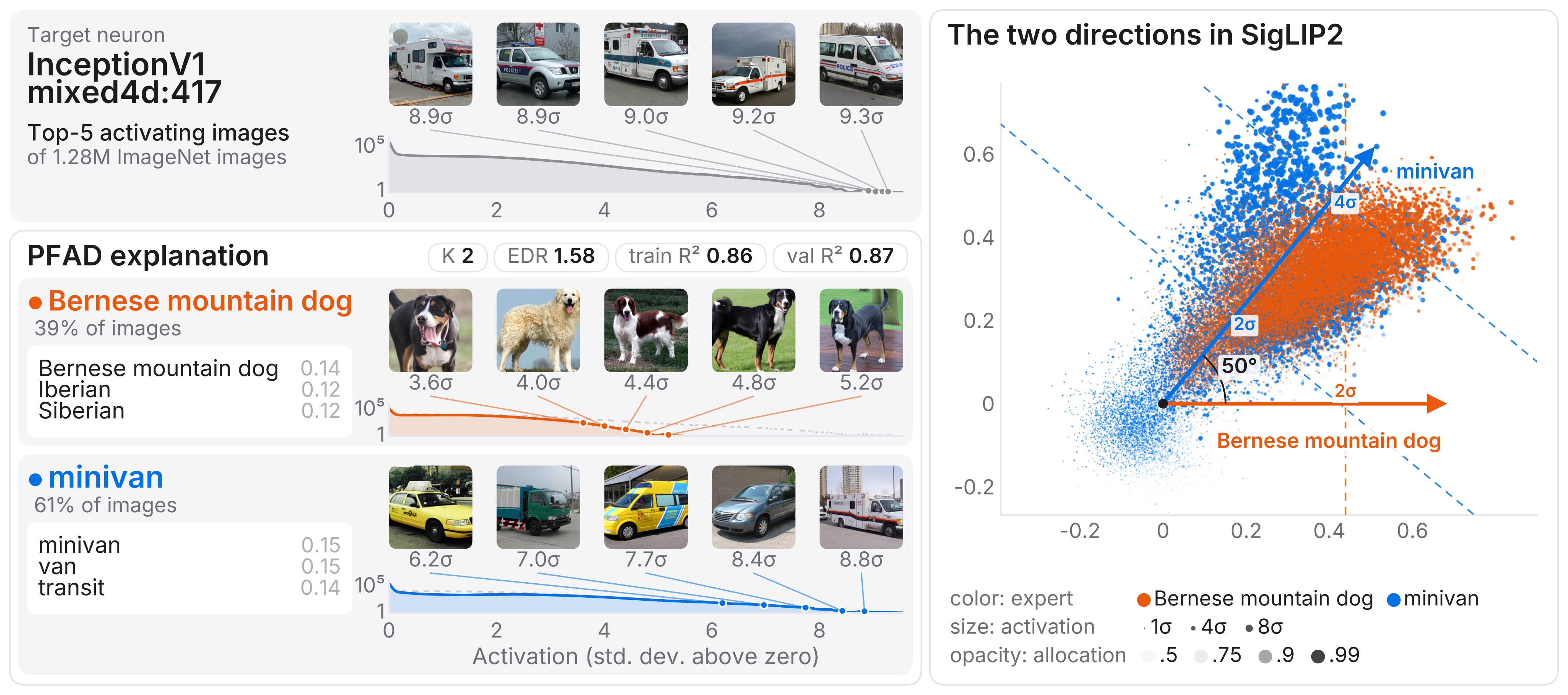}
    \caption{\textbf{PFAD decomposition of InceptionV1 neuron \texttt{mixed4d:417}.} \textit{Left:} The five highest-activating ImageNet images depict emergency vehicles. PFAD finds a dog expert at intermediate and a vehicle expert at the highest activations (EDR $=1.58$; train/validation $R^2=0.86/0.87$). Each expert is named by its top vocabulary term; listed terms give their SigLIP2 cosine similarity to the expert's peak prediction, images are examples routed to the expert, and curves compare its activations with the whole neuron (dashed). \textit{Right:} 40,000 images with nonzero activation projected onto the span of the two expert weight vectors, which preserves their $50^\circ$ angle (cosine $0.64$). Dashed lines: constant predicted activation. Color, size, and opacity: assigned expert, observed activation, and its softmax routing weight.}
  \label{fig:pfad_inceptionv1_417}
\end{figure}

EDR summarizes the geometry of a fitted decomposition, not an intrinsic count of semantic concepts. Its value depends on the dataset, reference embedding, routing, representative selection, and fidelity criterion (Appendix~\ref{app:edr_sensitivity}).

\Cref{fig:pfad_inceptionv1_417} illustrates the decomposition for InceptionV1 neuron \texttt{mixed4d:417}. Its five highest-activating images all depict emergency vehicles, while the decomposition also reveals a dog-related response at intermediate activations.

\section{Evaluation}
\label{sec:evaluation}

We evaluate PFAD in two stages. First, a controlled synthetic benchmark with known component structure tests whether PFAD recovers the correct decomposition and how it compares to baselines (\cref{sec:eval_synthetic}). Second, real-world neuron experiments assess whether PFAD produces interpretable and semantically coherent expert decompositions under external validation metrics, without claiming that these metrics alone establish a representation-independent count of concepts (\cref{sec:eval_external}).

\begin{figure*}[t]
  \centering
  \includegraphics[width=\textwidth]{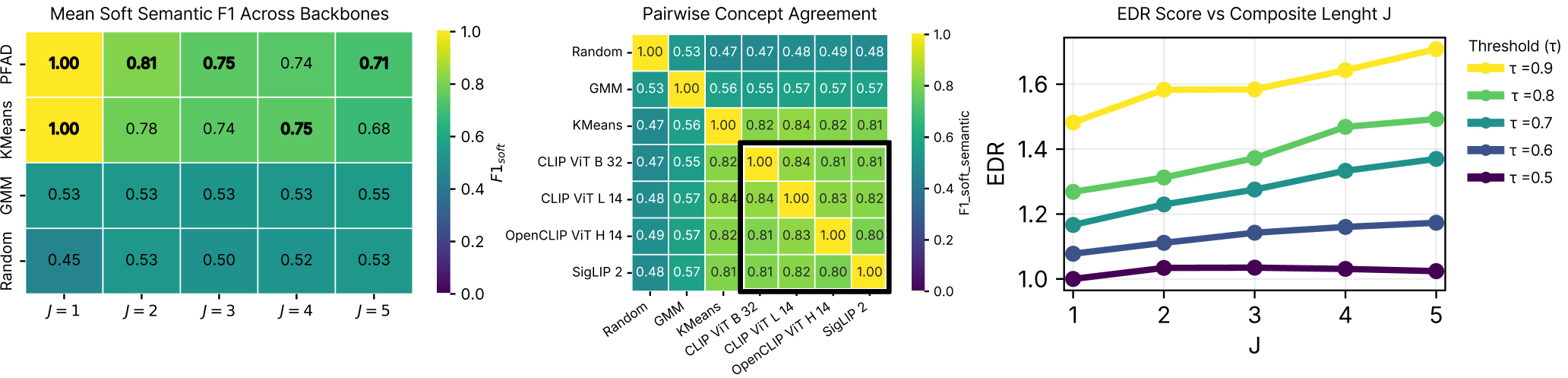}
  \vspace{-14pt}
\caption{\textbf{Synthetic benchmark results.} \textit{Left:} Mean soft semantic \(F1\) for known-\(K\) recovery across four VLM embedding spaces. PFAD generally achieves higher recovery scores, while using the full activation function rather than only top activations. Bold values indicate the best score for each composite length. \textit{Center:} Pairwise concept agreement between methods and PFAD runs with different ground embeddings. PFAD decompositions agree closely across CLIP ViT-B/32, CLIP ViT-L/14, OpenCLIP ViT-H/14, and SigLIP2. \textit{Right:} EDR versus composite length \(J\) for different validation-fidelity thresholds $\tau$. For thresholds $\tau \geq 0.6$, EDR increases monotonically with \(J\), indicating that it tracks effective synthetic complexity.}
\label{fig:synthetic_evaluation}
\vspace{-1em}
\end{figure*}

\subsection{Controlled Benchmark: Synthetic Polysemantic Neurons}
\label{sec:eval_synthetic}

Before applying PFAD to real neurons, we test it in a controlled setting where the ground-truth components are known. Unless stated otherwise, all controlled experiments in this section use the same synthetic construction. As atomic functions, we use CLIP ResNet50 image-text cosine similarities~\cite{radford2021learning} between each image and ImageNet class labels. Since negative cosine similarity does not indicate evidence for a class, we keep only positive responses:
\[
  g_i(\vx)=\mathrm{ReLU}(f_i(\vx)).
\]
The dataset is the ImageNet validation split, containing 50,000 images, divided into 40,000 training images and 10,000 validation images.

Given \(J\) source classes \(\sC=\{i_1,\ldots,i_J\}\), we construct two composite targets:
\begin{equation}
  f_{\max}^{\sC}(\vx)
  =
  \max_{i\in\sC} g_i(\vx),
  \qquad
  f_{\mathrm{lin}}^{\sC}(\vx)
  =
  \sum_{i\in\sC} w_i g_i(\vx),
  \quad
  \vw\sim\mathrm{Dirichlet}(0.5\,\mathbf{1}).
  \label{eq:synthetic_composites}
\end{equation}
The max composite corresponds to a fuzzy-logic OR operation, specifically the Gödel \(t\)-conorm, where a response is high if any source concept is strongly present. The random linear composite captures the additive view of polysemanticity, where several source concepts can contribute simultaneously to the same scalar feature.

To evaluate component recovery, we use a soft concept \(F1\) score. The goal is not to require exact recovery of the original ImageNet class names, but to test whether a method recovers components that point to the same semantic sources. Predicted components are therefore matched to ground-truth source classes by Hungarian matching and scored by a semantic similarity function \(\mathrm{sim}(\cdot,\cdot)\), which we instantiate as Wu--Palmer WordNet similarity~\cite{wup1994}, following prior use of the WordNet hierarchy for graded evaluation of open-ended predictions~\cite{ging2024openended}. For matched pairs \(\sM\), predicted components \(\hat{\sC}\), and ground-truth classes \(\sC\), we compute
\begin{equation}
  P_{\mathrm{soft}}=
  \frac{\sum_{(\hat c,c)\in\sM}\mathrm{sim}(\hat c,c)}
       {|\hat{\sC}|},
  \qquad
  R_{\mathrm{soft}}=
  \frac{\sum_{(\hat c,c)\in\sM}\mathrm{sim}(\hat c,c)}
       {|\sC|},
  \qquad
  F1_{\mathrm{soft}}=
  \frac{2P_{\mathrm{soft}}R_{\mathrm{soft}}}
       {P_{\mathrm{soft}}+R_{\mathrm{soft}}}.
  \label{eq:soft_f1}
\end{equation}
This rewards semantically aligned component recovery.

\textbf{Hyperparameter evaluation.} We tune PFAD on a separate synthetic benchmark with known atomic components, evaluating both source recovery using soft concept \(F1\) and expert monosemanticity using Clarity. This sweep uses SigLIP2 \cite{tschannen2025siglip} as the ground embedding space. The best trade-off in this sweep uses \(\lambda_{\mathrm{inter}}=25\) with no intra-expert attraction, so the main experiments retain inter-expert separation with usage balancing. See Appendix~\ref{app:evaluation:hyperparameter} for details.

\textbf{Source-regime recovery with known \(K\).} We next test whether PFAD recovers the atomic concepts used to construct each composite. Here, the number of components is fixed to the ground-truth value \(K=J\), isolating decomposition quality from model selection. We compare PFAD against three vision-embedding baselines: K-means on the top-25 activating training images, GMM fitted on all training embeddings with top-activation initialization, and random component assignments. For each \(J\in\{1,\ldots,5\}\), we sample 15 composites for each construction rule and evaluate recovery with soft concept \(F1\). \Cref{fig:synthetic_evaluation} (left) reports the results averaged across four VLM embedding spaces. PFAD generally achieves higher recovery scores than the baselines, although the advantage varies with composite length (Appendix~\ref{sec:recovery_k}).

\textbf{Recovery beyond VLM-derived targets.} To test whether PFAD's recovery depends on VLM-based target construction, we consider two additional families of synthetic features based on ResNet18 class logits and WordNet similarities. Each target combines three components, one of which produces moderate activations and is absent from the top-100 training examples. We fit PFAD using DINOv2 image embeddings with $K=3$. Although the hidden component accounts for 33.5\% and 27.1\% of held-out samples, respectively, it is missed by top-activation inspection. PFAD achieves hidden-component recall of 0.633 and 0.434, compared with 0.398 and 0.047 for the strongest clustering baseline in each setting (Appendix~\ref{app:nonvlm_recovery}, Table~\ref{tab:nonvlm_recovery}). These results show that PFAD can partially recover frequent response patterns missed by top-activation methods, without relying on VLM-derived targets.

\textbf{Sensitivity to the embedding space.} 
The next experiment asks whether PFAD's decompositions depend strongly on the choice of VLM embedding space. We repeat the known-\(K\) synthetic experiment using four ground embeddings: CLIP ViT-B/32, CLIP ViT-L/14, OpenCLIP ViT-H/14, and SigLIP2. For each composite, we compare each PFAD decomposition both to the ground-truth source classes and to the decompositions obtained with the other embeddings. As shown in \Cref{fig:synthetic_evaluation} (center), decompositions from different VLMs agree closely, yielding high pairwise soft \(F1\) scores. For these synthetic composites, PFAD retrieves similar source concepts across the four VLM embeddings.

\begin{wrapfigure}{r}{0.45\textwidth}
  \vspace{-1em}
  \centering
  \includegraphics[width=0.39\textwidth]{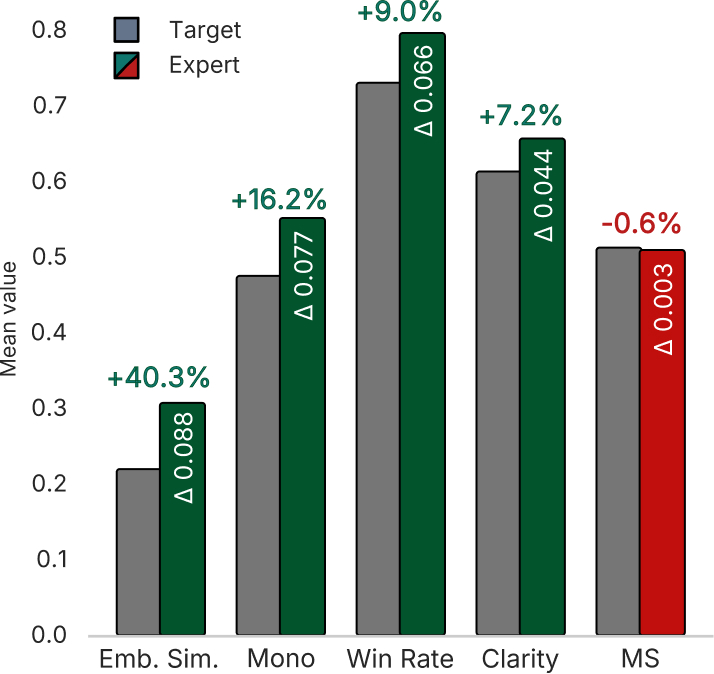}
  \caption{\textbf{Change in monosemanticity metrics after PFAD decomposition.} Monosemanticity metrics before (gray) and after (green/red) PFAD decomposition, with $\pm$ and $\Delta$ scores showing the change. Experts score higher on four of five metrics; MS is the only exception.}
  \label{fig:polysemanticity_metrics_change}
  \vspace{-3em}
\end{wrapfigure}

\textbf{EDR tracks synthetic complexity.} Finally, we test how EDR varies with the number of source components. We construct composites with increasing source cardinality \(J\in\{1,\ldots,5\}\), using both max and random-linear rules, and fit PFAD in the SigLIP2 embedding space without fixing \(K\). Instead, PFAD selects the number of experts required to reach a target validation-fidelity threshold $\tau$. For each fitted decomposition, we compute EDR and average across 15 composites per \(J\). \Cref{fig:synthetic_evaluation} (right) shows that mean EDR increases monotonically with $J$ for $\tau\geq 0.6$, giving a Spearman correlation of $1.0$ across the five group means. Thus, EDR follows the number of source components on average in this controlled setting, but does not directly recover their count.

\subsection{External Validation}
\label{sec:eval_external}

The following two experiments assess the decomposition against external standards that were not used during fitting.

\subsubsection{Concept Explanation Quality}
\label{sec:eval_cosy}
If PFAD decomposes a polysemantic neuron into functionally simpler components, each expert direction should be easier to describe with a single coherent concept than the original neuron. To test this, we evaluate PFAD's expert directions using CoSy~\cite{kopf2024cosy} on neurons drawn from four pre-trained models on the ImageNet dataset~\cite{russakovsky2015imagenet} (ResNet18~\cite{he2016deep}, ResNet50~\cite{he2016deep}, ViT-B/16~\cite{dosovitskiy2020image}, DINO ViT-S/8~\cite{caron2021emerging}) and one pre-trained on the Places365 dataset~\cite{zhou2017places} (ResNet50~\cite{he2016deep}). Image embeddings and concept retrieval use SigLIP2 with an 80/20 train/val split.

Each expert direction $u_k$ defines an activation profile over its assigned samples. For each expert, a concept description is obtained by retrieving the top-ranked vocabulary label from the SigLIP2 text encoder along the expert direction. We evaluate each description using the original neuron's activations on images generated from that description and on natural control images. CoSy reports receiver operating characteristic area under the curve (ROC AUC) and the difference in mean activation between generated and control images, divided by the standard deviation of control activations (MAD). PFAD evaluation scores are defined as the maximum CoSy score over experts for each neuron. This best-expert score asks whether the decomposition exposes at least one highly describable semantic regime. It is therefore not a direct one-to-one comparison with single-description methods, but a test of whether splitting a feature can reveal coherent concepts that may be obscured in the global activation profile. Additional aggregation variants, including mean and minimum scores, are reported in~\Cref{sec:cosy_variants} and show that minimum expert scores remain above chance on average for most models, with ViT-B/16 as the exception.

\begin{table}[t]
\caption{\textbf{Concept explanation quality (CoSy scores).} AUC and MAD scores compare neuron activations on concept-generated images with those on natural control images. We compare PFAD against three neuron description methods (MILAN, CLIP-Dissect, and INVERT) on CNN and ViT architectures trained on ImageNet and Places365. PFAD selects the highest-scoring expert explanation per neuron and averages over neurons. Higher values indicate better explanation quality; \textbf{bold} marks values within 0.005 of the best for each metric and model.}
\label{tab:cosy}
\centering
\small
\begin{tabular}{llccccc}
\toprule
& & \multicolumn{4}{c}{ImageNet} & \multicolumn{1}{c}{Places365} \\
\cmidrule(lr){3-6}\cmidrule(lr){7-7}
Method & & RN18 & RN50 & ViT-B/16 & DINO ViT-S/8 & RN50 \\
& & \textit{Avgpool} & \textit{Avgpool} & \textit{Features} & \textit{Layer~11} & \textit{Avgpool} \\
\midrule
\multirow{2}{*}{PFAD (ours)} & AUC & \textbf{0.94{$\pm$0.09}} & \textbf{0.96{$\pm$0.09}} & \textbf{0.89{$\pm$0.11}} & \textbf{0.95{$\pm$0.08}} & 0.92{$\pm$0.13} \\
& MAD & 3.79{$\pm$1.94} & 4.82{$\pm$2.47} & \textbf{1.69{$\pm$0.69}} & 4.18{$\pm$2.36} & \textbf{3.84{$\pm$2.64}} \\
\midrule
\multirow{2}{*}{MILAN} & AUC & 0.61{$\pm$0.23} & 0.44{$\pm$0.23} & 0.53{$\pm$0.19} & 0.59{$\pm$0.21} & 0.65{$\pm$0.28} \\
& MAD & 0.69{$\pm$1.35} & $-$0.08{$\pm$0.72} & 0.12{$\pm$0.76} & 0.37{$\pm$0.91} & 1.11{$\pm$1.67} \\
\midrule
\multirow{2}{*}{CLIP-Dissect} & AUC & 0.93{$\pm$0.11} & 0.95{$\pm$0.08} & 0.78{$\pm$0.19} & \textbf{0.95{$\pm$0.08}} & 0.92{$\pm$0.11} \\
& MAD & \textbf{3.85{$\pm$1.88}} & \textbf{4.98{$\pm$2.57}} & 1.29{$\pm$1.01} & \textbf{4.59{$\pm$2.62}} & 3.73{$\pm$2.39} \\
\midrule
\multirow{2}{*}{INVERT} & AUC & 0.93{$\pm$0.11} & \textbf{0.96{$\pm$0.06}} & \textbf{0.89{$\pm$0.17}} & 0.73{$\pm$0.27} & \textbf{0.94{$\pm$0.08}} \\
& MAD & 3.23{$\pm$1.72} & 4.62{$\pm$2.26} & 1.67{$\pm$0.82} & 2.70{$\pm$3.48} & 3.54{$\pm$1.99} \\
\bottomrule
\end{tabular}
\vspace{-1em}
\end{table}

In~\Cref{tab:cosy}, we compare PFAD against three established neuron description methods that operate on the original unsplit neuron: MILAN~\cite{hernandez2022natural}, CLIP-Dissect~\cite{oikarinen2023clipdissect}, and INVERT~\cite{bykov2023labeling}. All methods are evaluated on the same set of neurons and the same held-out image set. \Cref{tab:cosy} shows that PFAD delivers consistently strong CoSy scores across both architectures and datasets. PFAD is the only method within $0.005$ of the best AUC in four of five settings and achieves the top AUC and MAD on ViT-B/16. In contrast, CLIP-Dissect drops to $0.78$ on ViT-B/16 and INVERT to $0.73$ on DINO ViT-S/8. MILAN underperforms across all settings (AUC $0.44$-$0.65$, MAD near zero), while PFAD, CLIP-Dissect, and INVERT cluster tightly on the CNN backbones. Overall, under this best-expert evaluation, PFAD exposes at least one highly describable semantic regime across architectures, while avoiding some failure modes of single global descriptions.

\textbf{Expert monosemanticity after decomposition.} We compare monosemanticity before and after PFAD; see Appendix~\ref{app:polysemanticity_metrics} for details on the metrics. For each original neuron, we compute five polysemanticity metrics on its activation profile and then recompute them on the fitted expert activation profiles \(\vw_k^\top\vz+b_k\). As shown in \Cref{fig:polysemanticity_metrics_change}, PFAD improves nearly all metrics: embedding similarity increases by \(40.3\%\), Mono by \(16.2\%\), Win Rate by \(9.0\%\), and Clarity by \(7.2\%\). The only exception is MS, which changes by \(-0.6\%\). These metrics suggest that the fitted experts have more coherent activation profiles in the evaluation embedding space.

\textbf{Evaluation in an independent embedding space.} The original coherence metrics use the SigLIP2 space employed by PFAD during fitting. We therefore reevaluate fixed decompositions on 200 real neurons using independent InceptionV3 pool3 features. Each expert is scored separately, with scores averaged within each neuron. Embedding similarity, Mono, and Clarity improve by $+0.043$, $+0.034$, and $+0.021$, respectively. Win Rate is inconclusive, while MS decreases slightly. Thus, several improvements persist outside the fitting space, although their magnitude is smaller (Appendix~\ref{app:independent_coherence}).

\textbf{Reference-space sensitivity.} We rerun PFAD on 200 real neurons using five reference embeddings. Mean EDR ranges from 1.320 to 1.524 across four text-aligned VLMs, compared with 2.531 for DINOv2. Validation fidelity remains similar across embeddings ($R^2$ between 0.702 and 0.728), while the mean pairwise Spearman correlation of neuron rankings across the four VLMs is 0.398. EDR therefore depends on the reference representation and should be compared under a fixed protocol (Appendix~\ref{app:reference_sensitivity}).

\begin{table}[t]
  \centering
  \caption{\textbf{Comparison with multi-concept methods.} CoSy AUC and MAD under best / mean / min aggregation over each neuron's explanations, and semantic diversity of the explanations (MPD, mean $\pm$ std; higher is more distinct, see text). 50 neurons per model; all methods are scored on the raw neuron activation. PRISM-image and PURE-caption are our adaptations of PRISM and PURE to this setting (Appendix~\ref{app:multiconcept}). Bold marks the best value per column.}
  \label{tab:multiconcept}
  \resizebox{\textwidth}{!}{
  \setlength{\tabcolsep}{1.8pt}
  \begin{tabular}{l ccc ccc c ccc ccc c}
    \toprule
    & \multicolumn{7}{c}{RN18} & \multicolumn{7}{c}{RN50} \\
    \cmidrule(lr){2-8}\cmidrule(lr){9-15}
    & \multicolumn{3}{c}{AUC} & \multicolumn{3}{c}{MAD} & MPD & \multicolumn{3}{c}{AUC} & \multicolumn{3}{c}{MAD} & MPD \\
    \cmidrule(lr){2-4}\cmidrule(lr){5-7}\cmidrule(lr){9-11}\cmidrule(lr){12-14}
    Method & best & mean & min & best & mean & min & & best & mean & min & best & mean & min & \\
    \midrule
    PFAD (ours) & \textbf{0.94} & \textbf{0.80} & 0.61 & \textbf{3.79} & \textbf{2.17} & 0.59 & 0.72\small{$\pm$0.15} & \textbf{0.96} & \textbf{0.83} & 0.70 & \textbf{4.82} & 2.89 & 1.26 & \textbf{0.73}\small{$\pm$0.11} \\
    PRISM-image & 0.87 & 0.64 & 0.39 & 2.58 & 0.88 & $-$0.28 & \textbf{0.75}\small{$\pm$0.08} & 0.93 & 0.72 & 0.44 & 3.85 & 1.55 & $-$0.12 & 0.70\small{$\pm$0.10} \\
    PURE-caption & 0.85 & 0.75 & \textbf{0.64} & 2.91 & 1.94 & \textbf{0.97} & 0.68\small{$\pm$0.24} & 0.92 & \textbf{0.83} & \textbf{0.74} & 4.65 & \textbf{3.32} & \textbf{1.99} & 0.72\small{$\pm$0.22} \\
    \bottomrule
  \end{tabular}}
\end{table}

\textbf{Comparison to multi-concept methods.} Single-description methods give one score per neuron, so Table~\ref{tab:cosy} only compares them with PFAD's best expert. Therefore, we also compare PFAD with two methods that, like PFAD, give several explanations per neuron: PRISM~\cite{kopf2025capturing} and PURE~\cite{dreyer2024pure}. Since PRISM was built for language models and PURE outputs images rather than text, we adapt both to our setting and call the adapted versions PRISM-image and PURE-caption (differences are reported in Appendix~\ref{app:multiconcept}): PRISM-image groups the top-activating images by visual similarity and describes each group from the ImageNet class names of its images, and PURE-caption captions each cluster with a vision-language model. We score all explanations with CoSy on the same neurons and report the best, mean, and minimum score per neuron (Table~\ref{tab:multiconcept}). As PURE supports only CNNs, we use ResNet18 and ResNet50. PFAD has the highest best-explanation AUC and MAD on both models. Under mean aggregation, PFAD has the highest AUC on ResNet18 and ties PURE-caption at the reported precision on ResNet50; PURE-caption has the highest mean MAD on ResNet50. PURE-caption has the highest minimum AUC and MAD on both models. These comparisons use different numbers of explanations per neuron: two for PURE-caption, five for PRISM-image, and a variable number for PFAD. Consequently, best- and minimum-explanation scores also reflect differences in candidate count.

\textbf{Diversity of explanations.} A high best-expert score could also come from several paraphrases of one concept. To test this, we embed each neuron's explanations with all-MiniLM-L6-v2, a general-purpose sentence encoder unrelated to the SigLIP2 space used by PFAD, and compute their mean pairwise cosine distance (MPD in Table~\ref{tab:multiconcept}). Identical explanations have distance zero, so a method that repeats one concept for all components has an MPD of zero. We average MPD over neurons with at least two explanations (all 50 neurons, except 49 for PFAD on ResNet18). PFAD's explanations are more diverse than those of PURE-caption on both models and comparable to those of PRISM-image, which are more diverse on ResNet18 and less diverse on ResNet50. For example, PFAD splits ResNet18 neuron 464 into three experts described as ``Chippendale'', ``musical instrument'', and ``terra cotta''.

\begin{figure}[t]
  \centering
  \includegraphics[width=\textwidth]{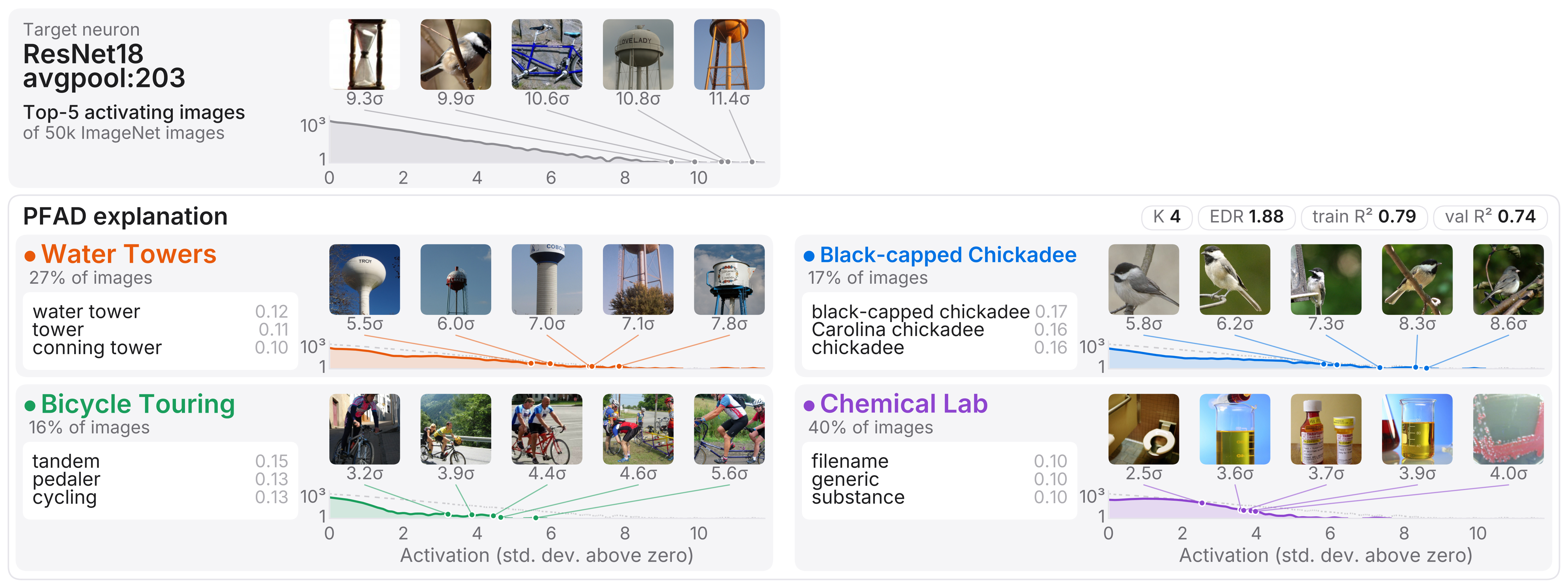}
  \caption{\textbf{PFAD decomposition of ResNet18 \texttt{avgpool:203}} (50k ImageNet images). Below the five highest-activating images, PFAD finds four affine experts in SigLIP2 space (EDR $=1.88$; train/validation $R^2=0.79/0.74$). Each expert is named by a VLM label of its top-predicted images and shown with its share of images, top vocabulary terms (SigLIP2 cosine), routed images with the highest predicted activation, and its activation distribution against the whole neuron (dashed). The fourth expert covers mostly lower activations and has no clear text match.}
  \label{fig:pfad_rn18_avgpool203}
\end{figure}

\begin{wraptable}{r}{0.47\columnwidth}
\vspace{-1.em}
\centering
\caption{\textbf{Semantic coherence of expert directions.} Percentage of neurons satisfying each property (P1--P3); see text.}
\label{tab:semantic_subclaims_lca}
\begin{tabular}{@{}lcccc@{}}
\toprule
Model & P1 & P2 & P1\&2 & P3 \\
\midrule
DINO ViT-S/8  & 85.4 & 87.5 & 72.9 & 63.2 \\
RN18          & 91.8 & 85.7 & 77.6 & 64.9 \\
RN50          & 88.0 & 76.0 & 64.0 & 64.7 \\
ViT-B/16      & 76.0 & 98.0 & 74.0 & 65.1 \\
\bottomrule
\end{tabular}
\end{wraptable}

\subsubsection{Coherent Semantic Directions}
\label{sec:eval_semantic_directions}
If a PFAD expert captures a coherent semantic mode in the chosen VLM space, text labels retrieved along its direction should satisfy three properties: (i) same-expert labels should be more semantically similar than labels from a different expert of the same neuron, (ii) both should be closer than random WordNet vocabulary, and (iii) semantic distance should increase progressively as the activation step moves farther from an anchor step. We use the same neurons as in \cref{sec:eval_cosy} for the four trained models. Each expert direction is divided into eleven activation-spectrum steps $\{\mathrm{step}_0, \ldots, \mathrm{step}_{10}\}$. Each step is represented by its top-5 retrieved WordNet synsets; the semantic distance between two labels is measured using the LCA distance (see \cref{app:metrics_def} for definition) between their synsets; we compute all pairwise label distances within the step sets and aggregate using the mean distance. To compare the semantic distance between experts, we use the labels from the top activation step.

\Cref{tab:semantic_subclaims_lca} summarizes the results across four models. Properties~1 and~2 (within-expert $\leq$ across-expert $\leq$ random vocabulary) hold jointly for 64.0--77.6\% of neurons. Separately, Property~1 holds for 76.0--91.8\% and Property~2 for 76.0--98.0\% across models. Property~3 (non-decreasing progression within expert) holds for about 64\% of neurons. Distance matrices and progression curves across all four models, reported in \Cref{app:semantic_directions}, confirm that this pattern is consistent across backbones.

\Cref{fig:pfad_rn18_avgpool203} shows how PFAD partitions the responses of ResNet18 neuron \texttt{avgpool:203}. Three experts have representative images of water towers, chickadees, and bicycles, all of which appear among the neuron's five highest-activating images. A fourth expert covers a more varied set of images, mostly at lower activations.

\section{Conclusion}
\label{sec:conclusion}

We introduced PFAD, a method for characterizing functional heterogeneity through affine decomposition, and the Effective Decomposition Rank (EDR), which summarizes the usage and geometric distinctness of the fitted experts. On controlled benchmarks, PFAD recovers known components and partially identifies response patterns missed by top-activation inspection. On real vision-model neurons, PFAD produces coherent expert descriptions, with several improvements persisting under evaluation in an independent embedding space.

EDR characterizes the fitted decomposition relative to a chosen reference representation and does not provide an intrinsic count of semantic concepts. PFAD currently uses scalar features, affine experts, and response-aware routing. Extending the method to other feature types and studying how the recovered regimes relate to causal mechanisms remain open directions (see Appendix~\ref{sec:limitations}).

\section*{Acknowledgements}

This work was partially funded by the ERC (853489-DEXIM) and the Alfried Krupp von Bohlen und Halbach Foundation, which we thank for their generous support.

The authors gratefully acknowledge the scientific support and resources of the AI service infrastructure \textit{LRZ AI Systems} provided by the Leibniz Supercomputing Centre (LRZ) of the Bavarian Academy of Sciences and Humanities (BAdW), funded by Bayerisches Staatsministerium f\"ur Wissenschaft und Kunst (StMWK).

The authors gratefully acknowledge the Gauss Centre for Supercomputing e.V. (\href{http://www.gauss-centre.eu}{www.gauss-centre.eu}) for funding this project by providing computing time on the GCS Supercomputer JUWELS at J\"ulich Supercomputing Centre (JSC).

We acknowledge support by the Federal Ministry of Research, Technology and Space (BMFTR) for BIFOLD26B.

\bibliographystyle{plainnat}
\bibliography{refs}
\newpage

\appendix

\section{Additional Related Work}
\label{app:related_work}

This appendix expands on the related work discussed in \cref{sec:related_work}.

\subsection{Concrete Examples of Polysemantic Features in Prior Work}
\label{app:related_work_polysemantic_examples}

Several studies report individual features or neurons that respond to multiple distinct concepts. In most cases, the evidence is empirical rather than formal: highly activating examples are inspected, feature visualizations are generated, or the feature is decomposed into cleaner components. We summarize representative examples below.

\begin{itemize}
    \item \textbf{Nguyen et al.}~\cite{nguyen2016multifaceted} present an early and influential example through the analysis of multifaceted feature visualizations.\\ \textbf{Example:} a ``grocery store'' class feature is described as activating for visually different cases, such as storefronts and rows of produce, and distinct facets corresponding to different produce types are further shown.\\
    \textbf{Evidence:} highly activating examples are clustered and the corresponding facets are visualized separately. The presence of several semantically distinct clusters and associated visualizations is taken as evidence that the feature does not correspond to a single coherent concept.

    \item \textbf{Olah et al.}~\cite{olah2017feature} provide one of the most widely cited visual demonstrations of polysemanticity.\\
    \textbf{Example:} a feature is shown that responds to two kinds of animal faces as well as to car bodies.\\
    \textbf{Evidence:} the argument is based on a combination of feature visualization and inspection of top-activating dataset examples. Both the optimized visualizations and the natural image examples separate into qualitatively different semantic groups, suggesting that the same feature mixes unrelated visual concepts.

    \item \textbf{Olah et al.}~\cite{olah2020zoom} give a particularly clear example in the circuits analysis of InceptionV1.\\
    \textbf{Example:} neuron 4e:55 is highlighted as responding to cat faces, cat legs, and shiny fronts of cars.\\
    \textbf{Evidence:} feature visualization is used to show that optimization recovers several distinct patterns, including cat facial structure, furry legs, and car fronts. The interpretation proposed by the authors is that the neuron is not detecting a single abstract property shared by all of these cases, but instead represents multiple distinct features within one unit.

    \item \textbf{O'Mahony et al.}~\cite{o2023disentangling} study polysemantic neurons in vision models through concept-vector decompositions.\\
    \textbf{Example:} neurons are reported whose highly activating examples include semantically different groups, such as apples and sports, peacocks and vans, or toilet-paper rolls and dog faces.\\
    \textbf{Evidence:} heterogeneous top-activating samples are first identified for a neuron and then separated into distinct concept groups. The fact that these groups can be represented by different concept vectors supports the claim that the original neuron is polysemantic.

    \item \textbf{Dreyer et al.}~\cite{dreyer2024pure} propose a method explicitly designed to turn polysemantic neurons into cleaner feature units.\\ \textbf{Example:} a neuron is highlighted whose activations mix concepts described as ``hairy dog'' and ``maze.''\\
    \textbf{Evidence:} top-activating examples are first shown to suggest mixed semantics, after which distinct relevant circuits associated with different subsets of activations are identified. The ability to split the original neuron into separate virtual units corresponding to cleaner concepts serves as evidence that the original neuron was polysemantic.

    \item \textbf{Elhage et al.}~\cite{elhage2022toy} provide a complementary theoretical perspective through synthetic experiments on superposition.\\
    \textbf{Example:} rather than focusing on a natural neuron in a trained model, toy settings are constructed in which multiple sparse features are represented in fewer dimensions.\\
    \textbf{Evidence:} because the data-generating process is controlled, the underlying features are known, which allows a direct demonstration that several features are encoded relative to the neuron basis. This provides a more mechanistic account of why polysemantic representations can emerge.
\end{itemize}

These studies examine polysemanticity through highly activating examples, feature visualizations, or post hoc decomposition. PFAD instead examines how affine experts fit feature responses across the sampled dataset.

\subsection{Polysemanticity Metrics}
\label{app:polysemanticity_metrics}

We summarize the implemented metrics used as proxies for semantic coherence. Let $s^+$ and $s^-$ contain the off-diagonal pairwise cosine similarities among the 32 highest-scoring images and 32 images sampled uniformly without replacement from the evaluation set, respectively. The random set may overlap the top set. Both vectors contain 992 ordered pairs, compared by position. Image embeddings are L2-normalized. Scores are the original neuron's activations or each expert's affine predictions.

\begin{itemize}
    \item \textbf{Embedding similarity} is the mean relative contrast $\operatorname{mean}[(s^+-s^-)/(s^-+10^{-8})]$.

    \item \textbf{Mono} is the arithmetic mean of Embedding similarity and Win Rate.

    \item \textbf{Win Rate} is $\operatorname{mean}[\mathbf{1}(s^+>s^-)]$. It compares embedding similarities and uses no human or model judge.

    \item \textbf{Clarity} is the mean off-diagonal cosine similarity among the 25 highest-scoring images~\cite{dreyer2025semanticlens}.

    \item \textbf{MS-score} is an activation-weighted mean pairwise cosine similarity~\cite{pach2025sparse}. With scores min--max normalized to a vector $a\in[0,1]^N$ and cosine-similarity matrix $S$, it is $(a^\top S a-\sum_i a_i^2)/[(\sum_i a_i)^2-\sum_i a_i^2]$, excluding self-pairs.
\end{itemize}

\section{Method Details}
\label{app:method}

\subsection{Basic Properties of the Effective Decomposition Rank}
\label{app:edr_properties}

The Effective Decomposition Rank (EDR) is designed to count components only when they are both active and geometrically distinct. This appendix makes that interpretation precise. Let \(\hat{\ve}_1,\ldots,\hat{\ve}_K\in\R^D\) be unit-norm expert representatives, and let \(q_k\geq 0\) be nonnegative expert weights satisfying \(\sum_{k=1}^K q_k=1\). For the EDR defined in the main text, \(q_k\) is the assignment frequency of expert \(k\). Define the weighted expert matrix \(\tilde{\mE}\in\R^{K\times D}\) by
\[
  \tilde{\ve}_k^\top=\sqrt{q_k}\hat{\ve}_k^\top,
\]
and let
\[
  \mS_q=\tilde{\mE}\tilde{\mE}^\top.
\]
If \(\lambda_i(\mS_q)\) are the eigenvalues of \(\mS_q\), we define the normalized spectrum
\[
  p_i=
  \frac{\lambda_i(\mS_q)}
       {\sum_j\lambda_j(\mS_q)}.
\]
The EDR is
\[
  \mathrm{EDR}
  =
  \exp\left(
  -\sum_i p_i\log p_i
  \right).
\]

\begin{proposition}[Basic properties of EDR]
\label{prop:edr_basic_properties}
Let \(\hat{\ve}_1,\ldots,\hat{\ve}_K\in\R^D\) be unit-norm expert representatives and let \(q_k\geq 0\), \(\sum_k q_k=1\). Let \(\mS_q=\tilde{\mE}\tilde{\mE}^\top\) be the weighted expert similarity matrix defined above. Then:
\begin{enumerate}
    \item \textbf{Boundedness.}
    \[
      1 \leq \mathrm{EDR}
      \leq \operatorname{rank}(\mS_q)
      \leq |\{k:q_k>0\}|
      \leq K.
    \]
    \item \textbf{Redundancy collapse.} If all active expert representatives are identical, then
    \[
      \mathrm{EDR}=1.
    \]
\end{enumerate}
\end{proposition}

\begin{proof}
Since \(\mS_q=\tilde{\mE}\tilde{\mE}^\top\), the matrix \(\mS_q\) is positive semidefinite. Its eigenvalues are therefore nonnegative, and the normalized eigenvalues \(p_i\) form a probability distribution over the nonzero spectrum. If \(r=\operatorname{rank}(\mS_q)\), then this distribution has support size at most \(r\). The Shannon entropy of a distribution supported on \(r\) elements lies between \(0\) and \(\log r\). Therefore,
\[
  0
  \leq
  -\sum_i p_i\log p_i
  \leq
  \log r.
\]
Exponentiating gives
\[
  1
  \leq
  \mathrm{EDR}
  \leq
  r
  =
  \operatorname{rank}(\mS_q).
\]
Moreover, only experts with \(q_k>0\) can contribute nonzero rows to \(\tilde{\mE}\), so
\[
  \operatorname{rank}(\mS_q)
  \leq
  |\{k:q_k>0\}|
  \leq K.
\]
This proves boundedness.

If all active expert representatives are identical, then every nonzero row of \(\tilde{\mE}\) is a scalar multiple of the same vector. Hence \(\tilde{\mE}\) has rank one, so \(\mS_q\) has exactly one nonzero eigenvalue. The normalized spectrum is therefore \(p=(1,0,\ldots,0)\), and
\[
  \mathrm{EDR}
  =
  \exp(0)
  =
  1.
\]
\end{proof}

\subsection{Vocabulary Construction}
\label{app:vocabulary}

The text vocabulary used for expert labeling is derived from WordNet~\citep{miller1995wordnet} noun synsets through a three-stage pipeline.

\textbf{Synset extraction.} All noun synsets are enumerated via \texttt{wn.all\_synsets(pos="n")}. Lemmas are normalized by replacing underscores with spaces. The \textit{main lemma} is the first lemma listed for the synset, and alternative lemmas are retained. This yields 82{,}115 entries.

\textbf{Frequency filtering.} Each main lemma is matched against captions from LAION-400M~\citep{schuhmann2021laion}. Synsets appearing in fewer than 100 captions are discarded, removing rare or highly specialized terms unlikely to correspond to visually distinguishable concepts in the embedding space.

\textbf{Deduplication.} When multiple synsets share the same main lemma, the most general synset (closest to the WordNet root in the hypernym hierarchy) is retained and the rest are removed. This ensures each surface form maps to a single vocabulary entry.

\textbf{Final statistics.} The pipeline reduces the vocabulary from 82{,}115 raw synsets to 39{,}524 unique entries (51.9\% reduction). Most lemmas are single-word forms (68.4\%); the median length is 9 characters. The vocabulary is embedded using the VLM text encoder for expert labeling. EDR is computed from image-derived expert representatives and their usage weights, independently of the text vocabulary. Table~\ref{tab:top_lemmas} lists the 20 most frequent lemmas by LAION-400M caption count.

\begin{table}[h]
\centering
\small
\caption{\textbf{Twenty most frequent vocabulary lemmas by LAION-400M caption count.} High-frequency entries include common nouns, color terms, and single-letter synsets whose counts are inflated by substring matching. These rarely appear as top-retrieved labels in practice because their VLM embeddings do not align with coherent visual content.}
\label{tab:top_lemmas}
\begin{tabular}{@{}rlrl@{}}
\toprule
Rank & Lemma & Frequency & WordNet definition (abbreviated) \\
\midrule
1  & a      & 26{,}864{,}530 & the 1st letter of the Roman alphabet \\
2  & at     & 15{,}387{,}764 & 100 at equal 1 kip in Laos \\
3  & black  & 13{,}573{,}273 & a person with dark skin \ldots \\
4  & stock  & 13{,}511{,}946 & capital raised by a corporation \ldots \\
5  & white  & 10{,}822{,}229 & a member of the Caucasoid race \\
6  & image  &  9{,}828{,}882 & the set of values of the dependent variable \ldots \\
7  & free   &  9{,}349{,}571 & people who are free \\
8  & set    &  7{,}821{,}777 & an abstract collection of numbers or symbols \\
9  & blue   &  7{,}437{,}338 & any organization whose uniforms are blue \\
10 & shirt  &  6{,}925{,}958 & a garment worn on the upper half of the body \\
11 & red    &  6{,}654{,}552 & a tributary of the Mississippi River \ldots \\
12 & vector &  5{,}999{,}583 & any agent that carries and transmits a disease \\
13 & t      &  5{,}955{,}636 & the 20th letter of the Roman alphabet \\
14 & design &  5{,}936{,}409 & an arrangement scheme \\
15 & home   &  5{,}537{,}692 & the country or state or city where you live \\
16 & gold   &  5{,}283{,}128 & a soft yellow malleable ductile metallic element \ldots \\
17 & print  &  5{,}177{,}518 & the text appearing in a printed publication \\
18 & dress  &  5{,}144{,}054 & a one-piece garment for a woman \ldots \\
19 & art    &  5{,}131{,}246 & the products of human creativity \ldots \\
20 & sale   &  4{,}845{,}409 & the state of being purchasable \ldots \\
\bottomrule
\end{tabular}
\end{table}

\subsection{Hyperparameters}
\label{app:hyperparameters}
Table~\ref{tab:hyperparameters} lists the main PFAD settings. Experiment-specific changes are described in the corresponding evaluation sections. The routing coefficients were selected using the separate synthetic hyperparameter sweep in \Cref{app:evaluation:hyperparameter}.

\begin{table}[h]
\centering
\small
\caption{\textbf{PFAD hyperparameters.} Default values are used in all experiments unless stated otherwise.}
\label{tab:hyperparameters}
\begin{tabular}{@{}llp{7cm}@{}}
\toprule
Parameter & Default & Description \\
\midrule
$K_{\max}$                         & 5     & Maximum number of experts searched \\
$\lambda$                          & 0.0   & Ridge coefficient in expert update (Eq.~\ref{eq:update}) \\
$\lambda_{\mathrm{intra}}$         & 0.0   & Intra-expert coherence weight \\
$\lambda_{\mathrm{inter}}$         & 25.0   & Inter-expert separation weight \\
$\gamma$                           & 0.0   & Minimum-usage bias strength \\
$\rho$                             & $1/K$ & Target minimum assignment fraction per expert \\
$M$                                & 50    & Top-activation samples used to compute prototype $\hat{p}_k$ \\
EM iterations                      & 10    & Maximum alternating sweeps per fixed $K$ \\
EM tolerance                       & $10^{-4}$ & Early stopping threshold on relative MSE change \\
$K$ patience                       & 2     & Consecutive $K$ values below $\Delta_{\min}$ before stopping search \\
$\Delta_{\min}$                    & 0.02  & Minimum validation $R^2$ gain to accept a larger $K$ \\
$K_{\rm eff}$ collapse threshold   & 1.2   & Models with $K_{\rm eff}$ below this are marked collapsed \\
Min-usage collapse threshold       & 0.05  & Experts with assignment fraction below this are flagged \\
Train / val split                  & 80/20 & Fraction of data used for fitting vs.\ model selection \\
Activation levels $\alpha$         & $\{1,3,5,10,20\}\,\sigma$ & Levels at which anchors are computed \\
Vocabulary top-$k$                 & 10    & Nearest text labels retrieved per anchor \\
\bottomrule
\end{tabular}
\end{table}

\section{Extended Synthetic Evaluation}
\label{app:additional_eval}

\subsection{Hyperparameter Evaluation}
\label{app:evaluation:hyperparameter}

\textbf{Routing mechanism.} The main PFAD experiments use residual routing with two weak regularization terms: inter-expert separation and usage balancing. For a sample \(n\) and candidate expert \(k\), the routing score is
\begin{equation}
  s_{nk}
  =
  r^2_{nk}
  +
  \lambda_{\mathrm{inter}}
  \frac{1}{K-1}
  \sum_{\ell\neq k}
  \max\!\left(0,\hat{\vz}_n^\top \hat{\vt}_\ell\right)
  -
  \eta\,\bar s\,\delta_k,
  \label{eq:app_routing_score}
\end{equation}
and the assignment is \(h(\vx_n,\tilde y_n)=\arg\min_k s_{nk}\). Here
\[
  r^2_{nk}=(\tilde y_n-\vw_k^\top\vz_n-b_k)^2,
  \qquad
  \hat{\vz}_n=\frac{\vz_n}{\|\vz_n\|_2}.
\]

For fixed prototypes and $K>1$, the term involving competing experts is equivalent, up to a constant independent of the assignment, to rewarding alignment with the selected expert's own prototype. Thus, $\lambda_{\mathrm{inter}}$ controls prototype alignment during routing rather than directly penalizing similarity between expert prototypes.

The vector \(\hat{\vt}_k\) is a running semantic prototype for expert \(k\). After each assignment sweep, we collect the top-\(L\) samples currently assigned to expert \(k\), ranked by target activation, and average their normalized VLM embeddings:
\begin{equation}
  \hat{\vt}_k
  =
  \frac{
    \frac{1}{|T_k|}
    \sum_{n\in T_k}\hat{\vz}_n
  }{
    \left\|
    \frac{1}{|T_k|}
    \sum_{n\in T_k}\hat{\vz}_n
    \right\|_2
  },
  \qquad
  T_k
  =
  \operatorname{TopL}_{n:h(\vx_n,\tilde y_n)=k}(\tilde y_n).
  \label{eq:app_routing_prototype}
\end{equation}

The balancing term discourages early expert collapse. Let \(q_k\) be the current smoothed usage estimate of expert \(k\), and let \(\rho\) be the target minimum usage. We define
\begin{equation}
  \delta_k
  =
  \frac{\max(0,\rho-q_k)}{\rho},
  \qquad
  q_k
  =
  \frac{N_k+1}{\sum_{\ell=1}^K N_\ell+K},
  \label{eq:app_usage_deficit}
\end{equation}
where \(N_k\) is the number of samples assigned to expert \(k\) so far in the current sweep. The score scale \(\bar s\) is the mean routing score in the current batch before applying the usage bonus. Thus, underused experts receive a bonus proportional to their usage deficit, but only through the routing score, not through the ridge update itself.

\textbf{Additional regularizer: intra-expert coherence.} We also tested an intra-expert coherence term,
\begin{equation}
  s_{nk}^{\mathrm{intra}}
  =
  s_{nk}
  -
  \lambda_{\mathrm{intra}}
  \hat{\vz}_n^\top \hat{\vt}_k.
  \label{eq:app_intra_regularizer}
\end{equation}
This term rewards assigning a sample to the expert whose own prototype is most aligned with the sample embedding. While it can make image grids visually more compact, it also risks routing by visual clustering rather than by functional residual fit. In the controlled benchmark, large \(\lambda_{\mathrm{intra}}\) values tended to under-split composites by pulling samples toward dominant prototypes, so we exclude this term from the main experiments.

\textbf{Hyperparameter sweep.} We select the routing hyperparameters on the controlled benchmark from \cref{sec:eval_synthetic}, where ground-truth source regimes are known. We sweep
\[
  \lambda_{\mathrm{inter}},\lambda_{\mathrm{intra}}
  \in
  \{0,1,5,10,25,50,100,1000\}
\]
independently and keep all other PFAD parameters fixed. These comparatively large values are natural in this setting because the regularization terms must be balanced against unnormalized squared residuals.

In contrast to the main experiments, this hyperparameter evaluation uses the unnormalized ImageNet logits of an ImageNet-trained ResNet18~\cite{he2016deep} as the atomic functions. We construct two types of composite targets: max composites and random linear composites. For each composite size \(J\in\{2,3,4,5\}\), we sample \(J\) source classes and build the corresponding synthetic target on the ImageNet validation set, using 40,000 images for training and 10,000 images for testing. The experiment does not fix \(K\) to the ground-truth number of source classes. Instead, PFAD performs its standard \(K\)-search over \(K=1,\ldots,8\). For each fixed \(K\), the inner alternating optimization stops when the relative objective change falls below \(0.01\), with a hard cap of 20 EM steps. The outer search stops once the training fidelity reaches the information threshold \(R^2\geq 0.85\); otherwise, it continues up to \(K=8\). Throughout this hyperparameter evaluation, PFAD is fitted in the SigLIP2 ground embedding space.

The sweep is designed to answer two questions. First, we test whether PFAD disentangles the composite function into the correct atomic components, measured by the soft concept \(F1\) score against the ground-truth source classes. Second, we test whether the resulting experts are individually monosemantic, measured by the Clarity score, i.e., the mean cosine similarity among CLIP embeddings of each expert's most activating images.

\begin{figure}[t]
  \centering
  \includegraphics[width=\textwidth]{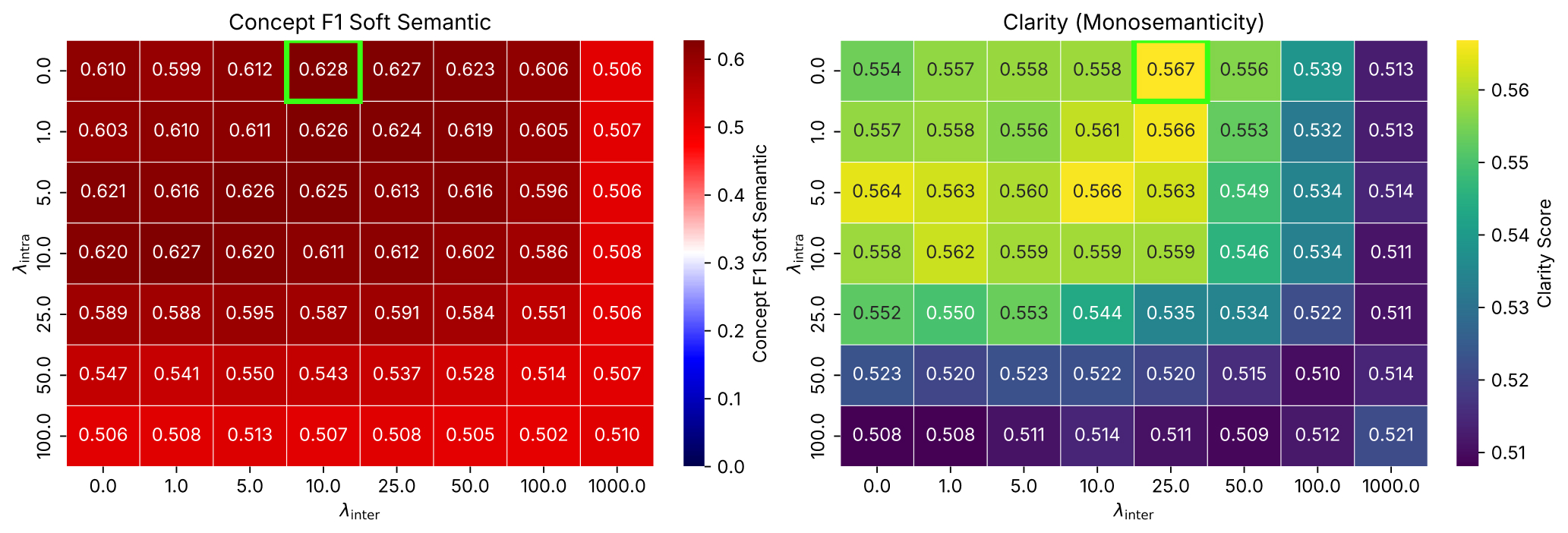}
  \caption{\textbf{Hyperparameter sweep for semantic routing regularization on the controlled benchmark.} We vary \(\lambda_{\mathrm{inter}}\) and \(\lambda_{\mathrm{intra}}\) independently and evaluate two criteria: soft concept \(F1\), measuring recovery of the ground-truth atomic components, and Clarity, measuring the monosemanticity of individual experts through the cosine similarity of CLIP embeddings of their most activating images. The best disentanglement score is obtained at \(\lambda_{\mathrm{inter}}=10,\lambda_{\mathrm{intra}}=0\), while the best Clarity score is obtained at \(\lambda_{\mathrm{inter}}=25,\lambda_{\mathrm{intra}}=0\). Since both optima occur with \(\lambda_{\mathrm{intra}}=0\), the sweep supports removing the intra-expert attraction term from the main routing objective. We use \(\lambda_{\mathrm{inter}}=25\) as the default because it gives the best expert monosemanticity while remaining close to the best concept-recovery score.}
  \label{fig:hyperparameter_evaluation}
\end{figure}

\Cref{fig:hyperparameter_evaluation} shows that the highest source-recovery score is obtained at $\lambda_{\mathrm{inter}}=10$, while the highest Clarity score is obtained at $\lambda_{\mathrm{inter}}=25$, both with $\lambda_{\mathrm{intra}}=0$. We use $\lambda_{\mathrm{inter}}=25$ in the main experiments, favoring expert coherence while retaining a source-recovery score close to the best setting.

\subsection{Source-Regime Recovery with Known \textit{K}}
\label{sec:recovery_k}
This experiment evaluates whether a decomposition recovers the atomic sources used to build the synthetic composite. To remove model-selection effects, all methods use the ground-truth number of components \(K=J\). We evaluate \(J\in\{1,2,3,4,5\}\), with 15 class sets per \(J\), and construct composites using the max and random-linear rules from \cref{eq:synthetic_composites}. The ImageNet validation split is divided into 40,000 training images and 10,000 validation images.

PFAD is compared against three baselines. K-means clusters the embeddings of the top-25 activating training images, representing the common top-activation inspection paradigm. GMM is initialized from the same top-activation anchors but is then fitted on all training embeddings. The random baseline assigns samples to uniformly random components. For each method, predicted components are decoded to ImageNet labels using the corresponding text embeddings and matched to the ground-truth source classes by Hungarian matching.

We report soft concept \(F1\), which scores a recovered component by semantic similarity to the matched source class rather than requiring exact label equality. For max composites, where each positive sample has a single active source, we additionally compute partition metrics against the ground-truth active-source assignment. For random-linear composites, where multiple sources can contribute simultaneously, we compute source-regime recovery by matching components to sources on the training split and evaluating the mapped assignments on validation data.

The experiment is repeated across multiple ground embedding spaces: CLIP ViT-B/32, CLIP ViT-L/14, OpenCLIP ViT-H/14, SigLIP2, and DINOv2 ViT-L/14. The main paper (\Cref{sec:eval_synthetic}) reports the average over the four vision-language backbones, excluding DINOv2 from that aggregate because it lacks native text alignment.

\subsection{Effect of Expert Aggregation on CoSy Scores}
\label{sec:cosy_variants}

To assess explanation quality beyond the best expert, we report CoSy scores under three aggregation strategies in~\Cref{tab:cosy-variants}. The standard PFAD score selects the best-matching expert per neuron; PFAD mean averages across all experts, capturing typical rather than peak quality; and PFAD min reports the lowest expert score, characterizing the weakest component. Mean minimum-expert AUC ranges from 0.61 to 0.72 for four models; for ViT-B/16, it is 0.50.

\begin{table}[t]
\caption{\textbf{CoSy scores under different expert aggregation strategies.} AUC and MAD for three CoSy aggregation variants of PFAD across models and datasets. PFAD evaluates the best-scoring expert per neuron; PFAD mean averages CoSy scores over all experts; PFAD min reports the lowest expert score. Each neuron uses the same fitted decomposition across aggregation variants; the variants differ only in how expert scores are aggregated for evaluation. Even PFAD min remains well above chance for most models, suggesting that even the lowest-scoring descriptions are informative on average. The exception is ViT-B/16, where minimum-scoring experts show near-chance performance.}
\label{tab:cosy-variants}
\centering
\small
\begin{tabular}{llccccc}
\toprule
& & \multicolumn{4}{c}{ImageNet} & \multicolumn{1}{c}{Places365} \\
\cmidrule(lr){3-6}\cmidrule(lr){7-7}
Method & & RN18 & RN50 & ViT-B/16 & DINO ViT-S/8 & RN50 \\
& & \textit{Avgpool} & \textit{Avgpool} & \textit{Features} & \textit{Layer~11} & \textit{Avgpool} \\
\midrule
\multirow{2}{*}{PFAD} & AUC & 0.94\(\pm\)0.09 & 0.96\(\pm\)0.09 & 0.89\(\pm\)0.11 & 0.95\(\pm\)0.08 & 0.92\(\pm\)0.13 \\
& MAD & 3.79\(\pm\)1.94 & 4.82\(\pm\)2.47 & 1.69\(\pm\)0.69 & 4.18\(\pm\)2.36 & 3.84\(\pm\)2.64 \\
\midrule
\multirow{2}{*}{PFAD mean} & AUC & 0.80\(\pm\)0.12 & 0.83\(\pm\)0.14 & 0.69\(\pm\)0.14 & 0.86\(\pm\)0.12 & 0.82\(\pm\)0.16 \\
& MAD & 2.17\(\pm\)1.19 & 2.89\(\pm\)1.81 & 0.79\(\pm\)0.62 & 2.54\(\pm\)1.38 & 2.44\(\pm\)1.68 \\
\midrule
\multirow{2}{*}{PFAD min} & AUC & 0.61\(\pm\)0.22 & 0.70\(\pm\)0.23 & 0.50\(\pm\)0.20 & 0.72\(\pm\)0.23 & 0.70\(\pm\)0.24 \\
& MAD & 0.59\(\pm\)1.15 & 1.26\(\pm\)1.67 & $-$0.01\(\pm\)0.79 & 1.19\(\pm\)1.37 & 1.16\(\pm\)1.58 \\
\bottomrule
\end{tabular}
\end{table}

\subsection{Metric Definitions}
\label{app:metrics_def}
\textbf{Lowest common ancestor (LCA) distance.} Using the lowest common ancestor (LCA), we define:
\[
d_{\text{lca}}(u,v) = \text{depth}(u) + \text{depth}(v) - 2\,\text{depth}(\text{LCA}(u,v)).
\]
This distance captures how far two concepts must traverse upward in the hierarchy to meet at a shared ancestor, assigning smaller values when concepts share a deeper, more specific ancestor.

\textbf{Wu-Palmer distance.} Wu-Palmer similarity is defined as:
\[
\text{sim}_{\text{wup}}(u,v) = \frac{2\,\text{depth}(\text{LCA}(u,v))}{\text{depth}(u) + \text{depth}(v)},
\]
which we convert to a distance via \( d_{\text{wup}} = 1 - \text{sim}_{\text{wup}} \). This formulation emphasizes the depth of the shared ancestor relative to the specificity of each concept, assigning lower distances to concept pairs that share a deep common ancestor.

\subsection{Semantic Coherence Across Models}
\label{app:semantic_directions}

\begin{figure*}[t]
\centering
\includegraphics[width=\linewidth]{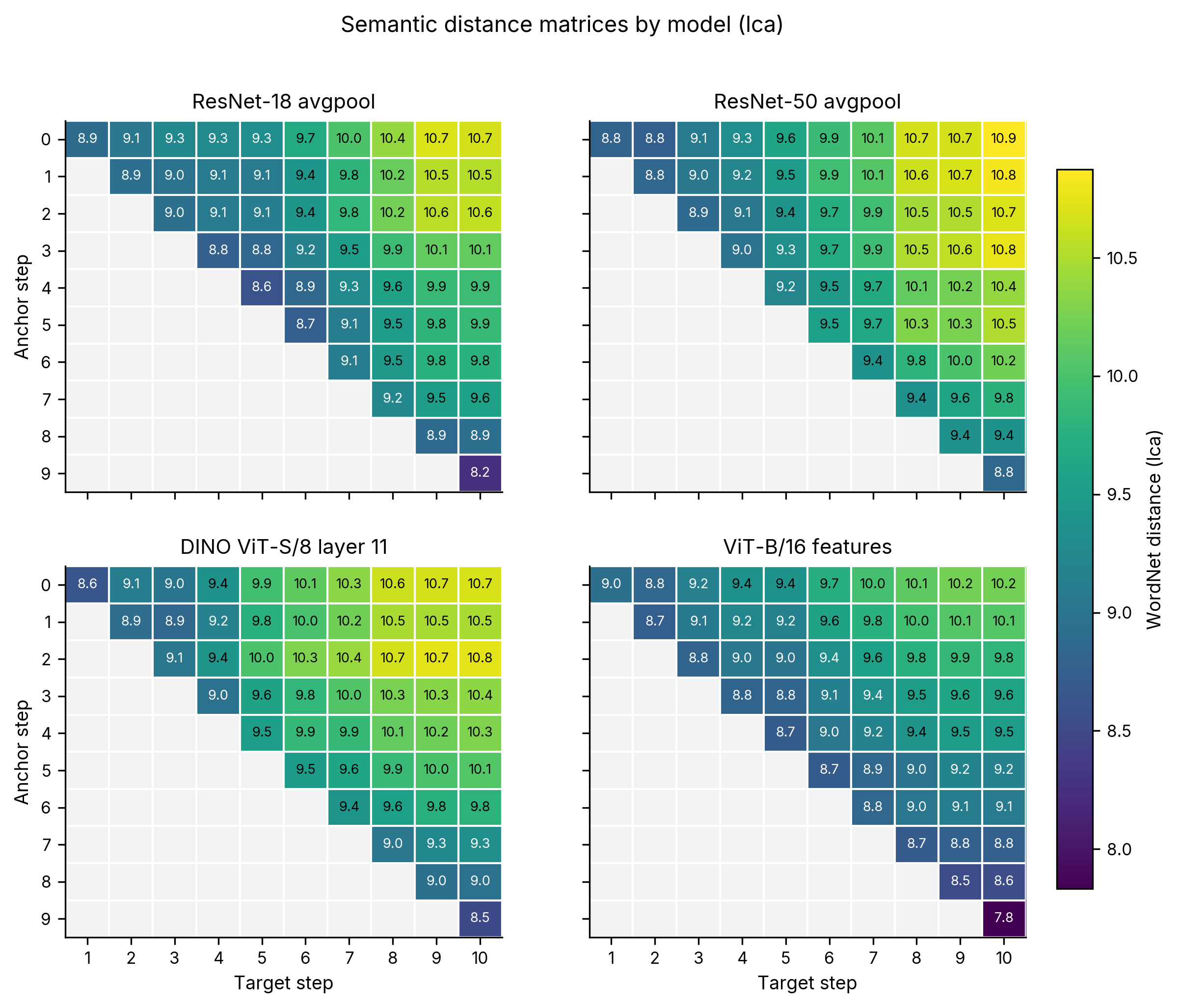}
\captionof{figure}{\textbf{Semantic distance matrices (LCA) across models.} Upper-triangular cells show mean pairwise LCA distance between activation-spectrum steps, averaged across all neurons. Warmer colors indicate larger semantic distance. The gradient from diagonal to upper-right corner is consistent across all four models, indicating that labels diverge progressively as activation steps grow further apart.}
\label{fig:semantic_distance_matrices}
\end{figure*}

\textbf{Distance matrices.} \Cref{fig:semantic_distance_matrices} shows the full $10 \times 10$ semantic distance matrix for each of the four backbones, averaged across neurons. Each cell $(i, j)$ with $j > i$ reports the mean LCA distance between step $i$ and step $j$. The consistent pattern across all models is that distances grow as $|i - j|$ increases, supporting the aggregate semantic progression reported in \cref{sec:eval_semantic_directions}. Diagonal entries (same-step self-distance) are shown for reference.

\begin{figure*}[t]
\centering
\includegraphics[width=\linewidth]{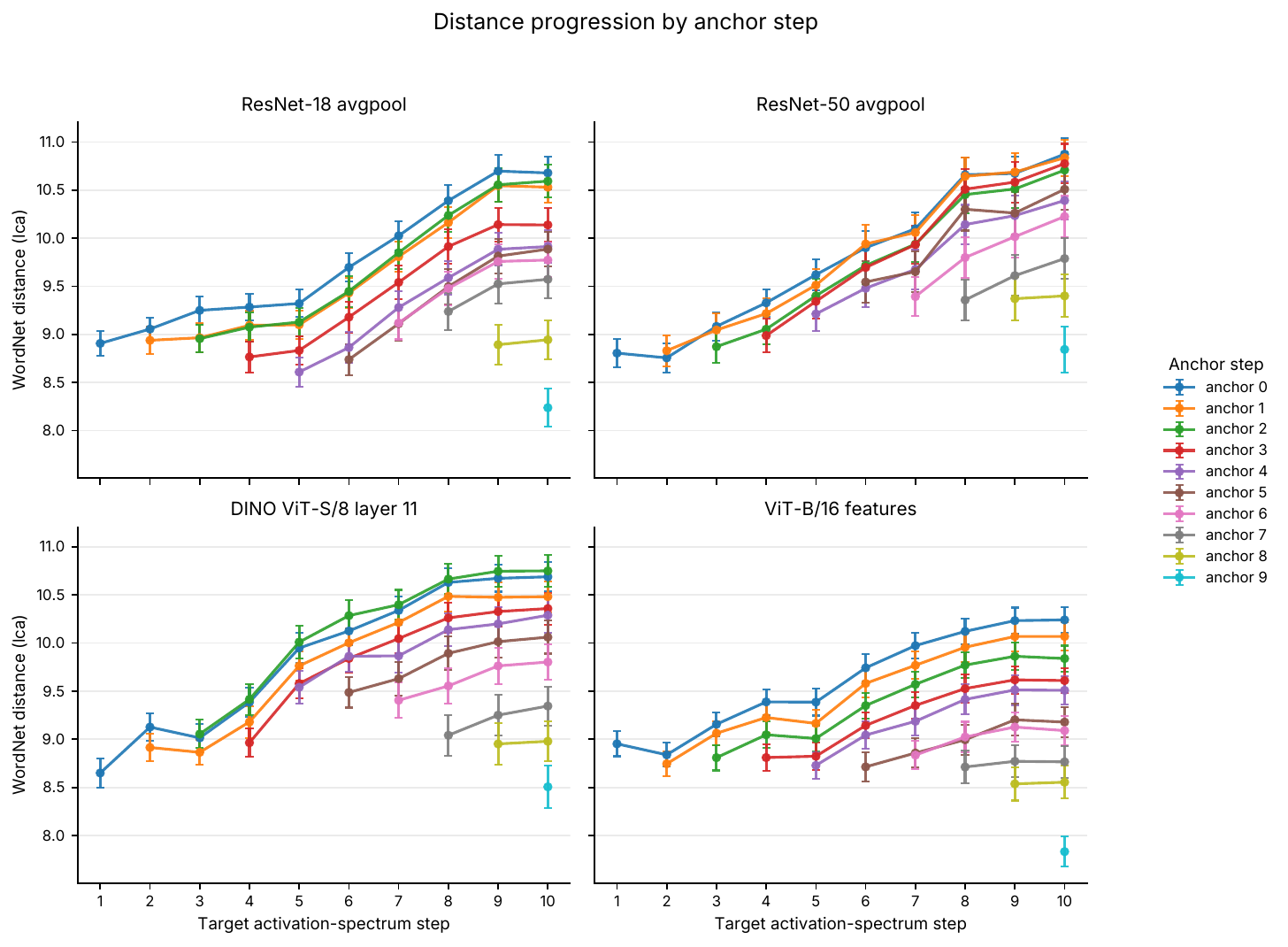}
\captionof{figure}{\textbf{Semantic distance progression by anchor step.} Each curve shows the mean LCA distance from a fixed anchor step to increasingly distant target steps, averaged across neurons and experts. Error bars show $\pm 1$ standard error. Distances increase consistently as the target step moves farther from the anchor, supporting the interpretation that expert directions encode gradual semantic transitions.}
\label{fig:distance_progression}
\end{figure*}

\paragraph{Progression curves.} \Cref{fig:distance_progression} plots the semantic distance from each anchor step to all later target steps. Curves originating from earlier anchors (anchors 0-2) reach larger distances by step 10 than those from later anchors, consistent with the matrix view. The error bars indicate standard error across neurons. The pattern is qualitatively stable across all four backbones, though the ViT-B/16 curves show somewhat slower growth relative to the ResNet models.

\subsection{Comparison with Adapted Multi-Concept Methods}
\label{app:multiconcept}

PRISM and PURE cannot be used directly in our evaluation, so we compare PFAD with adapted versions of both methods, called PRISM-image and PURE-caption. We keep the main steps of each method and list all changes below. The results therefore describe these adapted versions, not the original methods.

\paragraph{Shared setup.} All methods use the 50 neurons per model from Table~\ref{tab:cosy} and the same models as the rest of the paper (torchvision ImageNet weights). We score each explanation with the official CoSy code: we generate 50 images per explanation with Stable Diffusion XL and compare the neuron's activations on them with its activations on the 50{,}000 ImageNet validation images. For each neuron, we take the best, mean, and minimum score over its explanations and average over neurons.

\paragraph{PRISM-image.} PRISM samples text inputs from the top 1\% of a feature's activations, groups them into five clusters by their text embeddings, and describes the 20 highest-activating samples of each cluster with an LLM. We keep the top-1\% range, the five clusters, and the description of the 20 highest-activating samples per cluster, and change four parts: (i) each image is represented by its ImageNet class name, since images have no text; (ii) we use all 500 images in the top 1\% of the 50{,}000 validation images; (iii) we cluster the images by their embeddings from an external image model (DINOv2) instead of text embeddings, as PRISM also uses an external encoder; (iv) we describe each cluster with Qwen2.5-1.5B-Instruct instead of PRISM's default API model, Gemini 1.5 Pro. Since PRISM's prompt refers to text excerpts and highlighted tokens, we use the following prompt as the user message in Qwen's default chat template, where \texttt{\{class names\}} is the comma-separated list of unique class names of the cluster's 20 highest-activating images, ordered by decreasing activation; the answer is generated greedily (at most 20 new tokens, with the model's default repetition penalty of 1.1):
\begin{center}
\fbox{\parbox{0.95\linewidth}{\small\ttfamily
You are analyzing a neuron inside an image classification neural network. The neuron activates most strongly on images whose ground-truth class labels are:\\
\{class names\}\\[0.5em]
In 2-5 words, describe the single visual concept that best explains why this neuron responds to all of these classes together. Answer with only the short description, nothing else.}}
\end{center}

\paragraph{PURE-caption.} PURE splits a neuron into sub-features by clustering the relevance scores (CRP) of its top reference images. We run the official code with its default settings: full validation set, last convolutional block, and two clusters from 20 reference images. We change two parts: (i) we load the torchvision ImageNet weights used by all other methods instead of PURE's default timm weights, so that PURE explains the same neuron that CoSy scores; (ii) since PURE returns images, we caption each cluster with Qwen2.5-VL-3B-Instruct, using up to eight of its reference images. PURE only supports CNNs, so we evaluate it on ResNet18 and ResNet50.

\section{Additional Experimental Results}
\label{app:additional_results}

\subsection{Recovery Beyond VLM-Derived Targets}
\label{app:nonvlm_recovery}

We evaluate PFAD on synthetic targets whose components are not constructed from VLM similarities. We use two families of atomic functions: (i) pre-softmax class logits from a frozen ResNet18 and (ii) Wu-Palmer similarities between each image's ground-truth ImageNet class and a selected WordNet class. Each target combines three components associated with different ImageNet classes. We use 6,000 training, 2,000 validation, and 2,000 test images, with 6/2/2 images per ImageNet class.

We standardize each component using training-set statistics and construct the target as
\begin{equation}
  y(\vx)=
  \max\left\{
    \tilde g_1(\vx),
    \tilde g_2(\vx),
    0.1\tilde g_3(\vx)+b
  \right\}.
  \label{eq:nonvlm_target}
\end{equation}
For each class triple, we set $b$ to the empirical one-third quantile of $\max\{\tilde g_1,\tilde g_2\}-0.1\tilde g_3$ on the training split. This targets a one-third assignment share for the third component while suppressing its highest activations. Ties are assigned to the lowest-index source, which can reduce the third component's share for WordNet targets. The offset is fixed before evaluation on held-out data.

We evaluate 20 class triples with two initializations, using DINOv2 image embeddings, no text vocabulary, and fixed $K=3$. K-means and GMM are fitted to the embeddings of the 25 highest-activating training images. They assign all training and test images using embeddings alone; target predictions use per-cluster affine regressions fitted on the full training set with ridge coefficient $10^{-4}$. The third component accounts for 33.5\% of held-out ResNet18 targets and 27.1\% of WordNet targets, but is absent from the top-25 and top-100 activating training examples in every class set.

Components are matched to sources by Hungarian assignment on training-set source mass; the fixed mapping is evaluated on test images. PFAD test assignments use observed targets. We report 95\% percentile bootstrap intervals from 10,000 resamples of the 20 class sets, after averaging the two initializations within each set. Paired intervals use per-set method differences; these intervals quantify class-set variability after averaging initializations.

\begin{table}[t]
\centering
\caption{\textbf{Recovery on synthetic targets without VLM-derived components.} Recall refers to the hidden component, which is absent from the top-100 activating training examples. F1 is the prevalence-weighted mean of per-source F1 scores over all three sources. All methods use $K=3$.}
\label{tab:nonvlm_recovery}
\begin{tabular}{llccc}
\toprule
Target & Method & Recall & F1 & $R^2$ \\
\midrule
ResNet18 & PFAD & 0.633 & 0.400 & 0.673 \\
         & K-means & 0.372 & 0.254 & 0.424 \\
         & GMM & 0.398 & 0.219 & 0.456 \\
\midrule
WordNet & PFAD & 0.434 & 0.402 & 0.752 \\
        & K-means & 0.044 & 0.294 & 0.447 \\
        & GMM & 0.047 & 0.277 & 0.479 \\
\bottomrule
\end{tabular}
\end{table}

\Cref{tab:nonvlm_recovery} shows that PFAD achieves higher hidden-component recall than both clustering baselines in both target families. The paired 95\% confidence intervals for these improvements exclude zero. Recovery remains partial, and fixing $K=3$ does not test automatic selection of the number of components.

\subsection{Independent Evaluation of Expert Coherence}
\label{app:independent_coherence}

We evaluate the coherence of PFAD experts outside the embedding space used during fitting. We retain the SigLIP2-fitted decompositions for 200 real neurons and recompute the five coherence metrics using InceptionV3 pool3 features. The decompositions and expert assignments remain fixed. We evaluate every expert separately and average its scores within each neuron, using the metric definitions described in \cref{app:polysemanticity_metrics}.

\begin{table}[t]
\centering
\caption{\textbf{Expert coherence evaluated with independent InceptionV3 features on 200 neurons.} Changes are paired differences between the expert and original-neuron scores.}
\label{tab:independent_coherence}
\begin{tabular}{lccc}
\toprule
Metric & Original & Experts & Change [95\% CI] \\
\midrule
Embedding similarity
 & 0.2601 & 0.3029
 & +0.0428 [0.0122, 0.0729] \\
Mono
 & 0.4620 & 0.4962
 & +0.0342 [0.0065, 0.0617] \\
Win Rate
 & 0.6639 & 0.6895
 & +0.0256 [$-$0.0013, 0.0523] \\
Clarity
 & 0.5134 & 0.5340
 & +0.0207 [0.0080, 0.0331] \\
MS
 & 0.4197 & 0.4192
 & $-$0.0005 [$-$0.0008, $-$0.0002] \\
\bottomrule
\end{tabular}
\end{table}

As shown in \cref{tab:independent_coherence}, Embedding similarity, Mono, and Clarity improve under independent evaluation. Win Rate has a confidence interval containing zero, while MS decreases slightly. The improvements are smaller than those measured in SigLIP2.

We also evaluate coherence with DINOv2 features. Clarity and Win Rate increase by 0.0549 and 0.0681, respectively. We omit the ratio-based metrics for this embedding because their denominators are unstable.

\subsection{Reference-Space Sensitivity}
\label{app:reference_sensitivity}

We rerun PFAD on 200 real ImageNet neurons, including 50 neurons each from ResNet18, ResNet50, ViT-B/16, and DINO ViT-S/8. We use five reference embeddings, keeping the dataset, neurons, and remaining settings fixed.

\begin{table}[t]
\centering
\caption{\textbf{Mean EDR and validation reconstruction fidelity across five reference embedding spaces.}}
\label{tab:reference_sensitivity}
\begin{tabular}{lcc}
\toprule
Reference embedding & EDR & $R^2$ \\
\midrule
SigLIP2 & 1.320 & 0.718 \\
CLIP ViT-B/32 & 1.373 & 0.728 \\
CLIP ViT-L/14 & 1.360 & 0.719 \\
OpenCLIP ViT-H/14 & 1.524 & 0.702 \\
DINOv2 ViT-L/14 & 2.531 & 0.720 \\
\bottomrule
\end{tabular}
\end{table}

\Cref{tab:reference_sensitivity} shows that validation fidelity varies little across embeddings, while mean EDR differs substantially. The mean pairwise Spearman correlation of EDR rankings across the four text-aligned VLMs is 0.398. DINOv2 produces markedly higher EDR values despite comparable fidelity. EDR is therefore not invariant to the reference embedding.

\subsection{Oracle Versus Embedding-Only Routing}
\label{app:routing_ablation}

PFAD assigns samples using their observed activations. To examine the effect of this choice, we compare its response-aware router with linear and MLP routers that use only the reference embedding.

We evaluate the same 200 neurons as above. All methods use the number of experts selected by oracle PFAD for each neuron, keeping mixture capacity fixed. We compare reconstruction fidelity, EDR, sample assignments using the adjusted Rand index (ARI), and matched expert directions using cosine similarity.

\begin{table}[t]
\centering
\caption{\textbf{Response-aware and embedding-only routing on 200 real neurons.} ARI and expert-direction cosine are measured relative to oracle PFAD.}
\label{tab:routing_ablation}
\begin{tabular}{lcccc}
\toprule
Router & $R^2$ & EDR & ARI & Cosine \\
\midrule
Oracle PFAD
 & 0.721 & 1.319 & 1.000 & 1.000 \\
Embedding-only linear
 & 0.427 & 1.703 & 0.069 & 0.298 \\
Embedding-only MLP
 & 0.447 & 1.690 & 0.055 & 0.253 \\
\bottomrule
\end{tabular}
\end{table}

As shown in Table~\ref{tab:routing_ablation}, the embedding-only MLP retains 62.0\% of oracle reconstruction fidelity, but its assignments differ substantially from the oracle partition (ARI = 0.055). The matched expert-direction cosine is also low (0.253). Both embedding-only routers produce higher EDR despite lower fidelity. These results show that PFAD characterizes response-aware partitions, which need not be recoverable from the embedding alone.

\subsection{EDR Sensitivity to Hyperparameters}
\label{app:edr_sensitivity}

Table~\ref{tab:edr_sensitivity} reports EDR sensitivity on 50 fixed ResNet18 neurons. The dataset, neuron identities, reference embedding, and implementation are held constant across conditions. The baseline uses $\tau=0.70$, $M=25$, $\lambda_{\mathrm{inter}}=25$, and $K_{\max}=8$.

We vary the fidelity threshold, the number of representative samples, routing regularization, and the collapse criterion. We report mean selected $K$, mean EDR, paired EDR changes with 95\% confidence intervals, and Spearman rank correlation with the baseline.

\begin{table}[t]
\centering
\caption{\textbf{EDR sensitivity on 50 ResNet18 neurons.} Rank correlations are measured against the baseline configuration.}
\label{tab:edr_sensitivity}
\begin{tabular}{lcccc}
\toprule
Setting & Mean $K$ & EDR
 & $\Delta$EDR [95\% CI] & Rank corr. \\
\midrule
Baseline
 & 3.12 & 1.3551 & -- & -- \\
$\tau=0.65$
 & 2.84 & 1.3260
 & $-$0.0290 [$-$0.0594, $-$0.0022] & 0.711 \\
$\tau=0.75$
 & 3.64 & 1.4005
 & +0.0455 [0.0189, 0.0732] & 0.727 \\
$M=10$
 & 3.04 & 1.4368
 & +0.0817 [0.0611, 0.1023] & 0.866 \\
$M=50$
 & 3.04 & 1.2947
 & $-$0.0603 [$-$0.0819, $-$0.0395] & 0.834 \\
$\lambda_{\mathrm{inter}}=0$
 & 1.98 & 1.2376
 & $-$0.1175 [$-$0.1715, $-$0.0695] & 0.376 \\
$\lambda_{\mathrm{inter}}=50$
 & 3.82 & 1.4647
 & +0.1096 [0.0543, 0.1672] & 0.484 \\
Stricter collapse setting
 & 3.12 & 1.3551
 & 0.0000 & 1.000 \\
\bottomrule
\end{tabular}
\end{table}

Changes in the fidelity threshold primarily affect EDR through the selected number of experts. Among neurons retaining the same $K$, the EDR differences are small. The representative count affects EDR even at fixed $K$.

Routing regularization has the largest effect on neuron rankings, reducing the rank correlation with the baseline to 0.376 when disabled and 0.484 when increased to 50. The stricter collapse setting has no effect in this experiment. We hold $K_{\max}=8$ fixed and do not evaluate sensitivity to this parameter.

\section{Compute Resources}
\label{sec:resources}

PFAD computation for 50 neurons requires less than one hour on a single NVIDIA A100 GPU. CoSy evaluation for a single neuron takes approximately 3 minutes using distributed inference across 4 NVIDIA A100 GPUs with PyTorch Distributed.

\section{Limitations}
\label{sec:limitations}

The main limitations are as follows.

\paragraph{Reference-relative measurement.} EDR depends on the reference embedding used to fit PFAD and compute expert representatives. The real-neuron experiments show substantial differences in EDR across embedding spaces, even when reconstruction fidelity remains similar. The score also depends on the dataset, routing procedure, and model-selection settings. EDR values should therefore be compared under a fixed reference representation and evaluation protocol.

\paragraph{Affine expert class.} Affine decomposition does not identify semantic multiplicity in general. A feature that sums several linearly represented concepts can be represented by a single affine expert, whereas a nonlinear response to one concept can require several experts. Moreover, EDR summarizes the geometry and usage of expert representatives rather than differences between the experts' response functions. Low EDR therefore does not establish semantic purity, and high EDR does not establish the presence of multiple unrelated concepts.

\paragraph{Hard partition and scalar targets.} PFAD assigns each sample to a single expert, although multiple concepts may contribute to the same scalar activation, as in our additive synthetic composites. The resulting partition is therefore not necessarily a unique decomposition into underlying concepts. Extending PFAD to vector-valued targets or soft mixtures is left to future work.

\paragraph{Oracle routing.} PFAD uses the observed activation~$y_n$ during assignment, so it should be interpreted as an oracle measurement procedure rather than a deployable routing model. The resulting EDR characterizes how the observed feature response can be decomposed over a dataset using affine experts in the reference embedding space. It does not measure the complexity of a router that predicts expert identity from~$z_n$ alone. Consequently, applying the fitted decomposition to new inputs requires observing their feature activations and recomputing assignments, or training a separate non-oracle router. A learned router may produce different partitions from the oracle assignments used to compute EDR.

\paragraph{Scalability.} PFAD streams through the data and avoids loading the full dataset into memory, but the alternating optimization is repeated for each neuron and each candidate~$K$. Repeating these fits for thousands of neurons increases computational cost. The batched multi-neuron variant described in the implementation shares I/O across neurons, but further efficiency improvements ---such as amortized initialization or early stopping based on fast proxy statistics--- would be valuable for deployment at the scale of full model audits.

\newpage
\section*{NeurIPS Paper Checklist}

\begin{enumerate}

\item {\bf Claims}
    \item[] Question: Do the main claims made in the abstract and introduction accurately reflect the paper's contributions and scope?
    \item[] Answer: \answerYes{}
    \item[] Justification: The abstract and introduction claim (C1) a formal definition of polysemanticity as functional heterogeneity, (C2) the PFAD algorithm, (C3) the EDR score, and (C4) validation on synthetic benchmarks and real vision features. All four claims are substantiated in the corresponding sections: the definition and algorithm in \cref{sec:method}, the synthetic benchmark in \cref{sec:eval_synthetic}, and the external validation in \cref{sec:eval_external}. 

\item {\bf Limitations}
    \item[] Question: Does the paper discuss the limitations of the work performed by the authors?
    \item[] Answer: \answerYes{}
    \item[] Justification: Limitations are discussed in the conclusion and appendix.

\item {\bf Theory assumptions and proofs}
    \item[] Question: For each theoretical result, does the paper provide the full set of assumptions and a complete (and correct) proof?
    \item[] Answer: \answerYes{}
    \item[] Justification: Proposition~\ref{prop:edr_basic_properties} provides theoretical guarantees for EDR, including boundedness and redundancy collapse.

    \item {\bf Experimental result reproducibility}
    \item[] Question: Does the paper fully disclose all the information needed to reproduce the main experimental results of the paper to the extent that it affects the main claims and/or conclusions of the paper (regardless of whether the code and data are provided or not)?
    \item[] Answer: \answerYes{}
    \item[] Justification: All datasets used (ImageNet validation set, Places365) are publicly available and cited. The four VLM backbones are listed in \cref{sec:eval_synthetic}. The synthetic benchmark construction is described in full in \cref{sec:eval_synthetic}, including the ResNet-50 logit basis functions, the two composite rules, the class-selection procedure, and the 80/20 train/validation split. PFAD hyperparameters are reported in \cref{app:hyperparameters}.

\item {\bf Open access to data and code}
    \item[] Question: Does the paper provide open access to the data and code, with sufficient instructions to faithfully reproduce the main experimental results, as described in supplemental material?
    \item[] Answer: \answerNo{}
    \item[] Justification: Code will be released upon acceptance.

\item {\bf Experimental setting/details}
    \item[] Question: Does the paper specify all the training and test details (e.g., data splits, hyperparameters, how they were chosen, type of optimizer) necessary to understand the results?
    \item[] Answer: \answerYes{}
    \item[] Justification: The 80/20 train/validation split, VLM backbone details, vocabulary construction pipeline, and PFAD hyperparameters (including the regularization grid search used to select $\lambda_{\mathrm{intra}}$ and $\lambda_{\mathrm{inter}}$) are reported in the paper and \cref{app:hyperparameters}. 

\item {\bf Experiment statistical significance}
    \item[] Question: Does the paper report error bars suitably and correctly defined or other appropriate information about the statistical significance of the experiments?
    \item[] Answer: \answerYes{}
    \item[] Justification: CoSy scores in \cref{tab:cosy} and \cref{tab:cosy-variants} are reported as mean $\pm$ standard deviation across neurons. Semantic distance progression curves in \cref{fig:distance_progression} show $\pm 1$ standard error across neurons and experts. The synthetic benchmark reports results aggregated over 25 sampled class sets per condition.

\item {\bf Experiments compute resources}
    \item[] Question: For each experiment, does the paper provide sufficient information on the computer resources (type of compute workers, memory, time of execution) needed to reproduce the experiments?
    \item[] Answer: \answerYes{}
    \item[] Justification: The compute resources for PFAD and CoSy evaluation are reported in~\Cref{sec:resources}.
    
\item {\bf Code of ethics}
    \item[] Question: Does the research conducted in the paper conform, in every respect, with the NeurIPS Code of Ethics \url{https://neurips.cc/public/EthicsGuidelines}?
    \item[] Answer: \answerYes{}
    \item[] Justification: The paper proposes a method for measuring interpretability properties of vision models. It uses only publicly available datasets and pretrained models, involves no human subjects, and raises no foreseeable ethical concerns.

\item {\bf Broader impacts}
    \item[] Question: Does the paper discuss both potential positive societal impacts and negative societal impacts of the work performed?
    \item[] Answer: \answerNA{}
    \item[] Justification: This is foundational interpretability research that introduces a measurement tool for neuron polysemanticity. It does not propose a deployed system, generate synthetic media, or enable a direct path to harmful applications. Positive societal impact may arise indirectly through improved understanding of neural network representations, which supports AI transparency and safety research.

\item {\bf Safeguards}
    \item[] Question: Does the paper describe safeguards that have been put in place for responsible release of data or models that have a high risk for misuse (e.g., pre-trained language models, image generators, or scraped datasets)?
    \item[] Answer: \answerNA{}
    \item[] Justification: The paper does not release new datasets or generative models. It uses only publicly available pretrained vision models and standard image benchmarks, none of which pose elevated misuse risk.

\item {\bf Licenses for existing assets}
    \item[] Question: Are the creators or original owners of assets (e.g., code, data, models), used in the paper, properly credited and are the license and terms of use explicitly mentioned and properly respected?
    \item[] Answer: \answerYes{}
    \item[] Justification: All datasets (ImageNet, Places365, LAION-400M), pretrained models (ResNet-18, ResNet-50, ViT-B/16, DINO ViT-S/8, CLIP, SigLIP2, DINOv2), and external tools (WordNet, CoSy, MILAN, CLIP-Dissect, INVERT) are properly cited. ImageNet and Places365 are used under their standard academic research licenses.

\item {\bf New assets}
    \item[] Question: Are new assets introduced in the paper well documented and is the documentation provided alongside the assets?
    \item[] Answer: \answerNo{}
    \item[] Justification: The paper introduces the PFAD codebase as a new asset and will release it upon acceptance. Documentation will be provided alongside the code.

\item {\bf Crowdsourcing and research with human subjects}
    \item[] Question: For crowdsourcing experiments and research with human subjects, does the paper include the full text of instructions given to participants and screenshots, if applicable, as well as details about compensation (if any)? 
    \item[] Answer: \answerNA{}
    \item[] Justification: The paper does not involve crowdsourcing or research with human subjects.

\item {\bf Institutional review board (IRB) approvals or equivalent for research with human subjects}
    \item[] Question: Does the paper describe potential risks incurred by study participants, whether such risks were disclosed to the subjects, and whether Institutional Review Board (IRB) approvals (or an equivalent approval/review based on the requirements of your country or institution) were obtained?
    \item[] Answer: \answerNA{}
    \item[] Justification: The paper does not involve human subjects research and therefore requires no IRB approval.

\item {\bf Declaration of LLM usage}
    \item[] Question: Does the paper describe the usage of LLMs if it is an important, original, or non-standard component of the core methods in this research? Note that if the LLM is used only for writing, editing, or formatting purposes and does \emph{not} impact the core methodology, scientific rigor, or originality of the research, declaration is not required.
    %this research? 
    \item[] Answer: \answerNA{}
    \item[] Justification: LLMs are not used as a component of the core method. 

\end{enumerate}

\end{document}